\documentclass[10pt,twocolumn,letterpaper]{article}

\usepackage{xcolor}

\usepackage[pagenumbers]{cvpr}
\input{glyphtounicode}
\usepackage{amsmath,amssymb,amsthm}
\usepackage{xcolor}
\usepackage{enumitem}
\usepackage{booktabs}
\usepackage{longtable}
\usepackage{array}
\usepackage{graphicx}
\usepackage{multirow}
\usepackage{colortbl}
\usepackage{siunitx}
\usepackage[ruled]{algorithm}
\definecolor{cvprblue}{rgb}{0.21,0.49,0.74}
\definecolor{rapblue}{HTML}{0072B2}\definecolor{rapbg}{HTML}{EAF3FA}\definecolor{rapdeep}{HTML}{00507D}
\definecolor{shrinkdeep}{HTML}{006B4E}\definecolor{probedeep}{HTML}{9A4E7A}\definecolor{muted}{HTML}{666666}
\usepackage[pagebackref,breaklinks,colorlinks,allcolors=cvprblue]{hyperref}
\hypersetup{pdftitle={RAP: Resolution-Aware World-Model Planning via Error-Guided Early Stopping},pdfauthor={Bo Yan, Qianhong Zhao, Peng Wang, Chen Chen, Huiyuan Chen, Song Wang}}

\def\confName{}
\def\confYear{}

\usepackage{placeins}

\newtheorem{proposition}{Proposition}
\title{\makebox[\textwidth][c]{RAP: Resolution-Aware World-Model Planning via Error-Guided Early Stopping}}
\author{
Bo Yan$^{1}$\quad Qianhong Zhao$^{2}$\quad Peng Wang$^{2}$\quad Chen Chen$^{1}$\quad Huiyuan Chen$^{3}$\quad Song Wang$^{1}$\\[4pt]
$^{1}$University of Central Florida\quad $^{2}$University of Virginia\quad $^{3}$Amazon\\[2pt]
{\tt\small bo.yan@ucf.edu, qz2nv@virginia.edu, pw7nc@virginia.edu,}\\
{\tt\small chen.chen@crcv.ucf.edu, huiyuach@amazon.com, song.wang@ucf.edu}
}

\begin{document}
\twocolumn[{%
\renewcommand\twocolumn[1][]{#1}%
\maketitle
}]
\begin{abstract}
World-model planners choose a robot's actions by refining candidate action sequences over a fixed number of search rounds, and each round evaluates every candidate with the world model.
However, additional rounds can keep lowering the predicted goal cost while the executed plan gets worse.
Choosing the number of rounds for a new task is difficult, because tuning it requires success labels or scene resets, and stopping rules that monitor the predicted cost keep searching as long as that cost falls.
Through theoretical analysis and controlled error injections, we show that prediction errors that persist across rounds repeatedly favor plans whose cost is underestimated, turning small predicted improvements into execution losses.
Building on this analysis, we introduce Resolution-Aware Planning (RAP), which stops search once a round's predicted gain falls below an estimated \emph{cost resolution}, the predicted-gain level at which the expected improvement in actual goal cost becomes zero.
RAP estimates this resolution by scaling the typical cost prediction error of executed plans with a coefficient calibrated on other image-encoder families, and therefore requires no target-task success labels or scene resets.
A complementary progress check limits the search when execution realizes little of the predicted progress.
Experiments span four world models and two planners on manipulation tasks and recorded real-world navigation queries.
Across 12 closed-loop budget tests, RAP uses 29\% fewer world-model evaluations per decision on average, with success rates comparable to the default.
On Meta-World Reach, RAP improves success by 15.5 percentage points while using 43\% of the default model evaluations.
\end{abstract}

\section{Introduction}
\label{sec:introduction}
\begin{figure}[t]
\centering
\includegraphics[width=\linewidth]{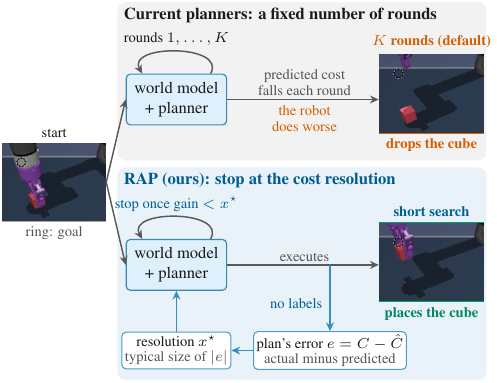}
\caption{\textbf{Current world-model planners typically search for a fixed number of rounds. RAP stops the search once a round's predicted cost reduction falls below the model's estimated cost resolution.} Top: over the default $K=30$ rounds the predicted cost falls, yet on this LeWM~\cite{maes2026lewm} Cube~\cite{park2025ogbench} start the robot drops the cube. Bottom: RAP sets the resolution $x^\star$ from the plan's error $e$ of executed plans. Consequently, it needs no success labels. The bottom frame shows a five-round search from the same start.}
\label{fig:setting}
\end{figure}

\begin{figure*}[t]
\centering
\includegraphics[width=\textwidth]{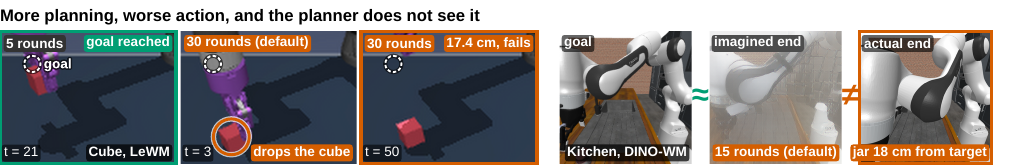}
\caption{\textbf{Two tasks on which a longer search acts worse while the planner's predicted cost keeps falling.} Left: on a LeWM~\cite{maes2026lewm} Cube~\cite{park2025ogbench} start, 5 rounds per decision place the cube at the goal (ring), and the default 30 rounds drop it. Right: in a DINO-WM~\cite{zhou2025dinowm} RoboCasa~\cite{nasiriany2024robocasa} kitchen task, the default 15-round plan looks right in imagination but leaves the jar 18\,cm from its target.}
\label{fig:tasks}
\end{figure*}

\relax

World-model planners choose a robot's actions by predicting the outcomes of candidate action sequences with a learned dynamics model~\cite{chua2018pets,hafner2019planet,hansen2024tdmpc2}. In visual goal-conditioned planning, each candidate is evaluated by the distance between its predicted end state and the goal, which we call the \emph{predicted cost}~\cite{zhou2025dinowm,sobal2025pldm,assran2025vjepa2} (Fig.~\ref{fig:setting}, top).
Sampling-based planners such as CEM~\cite{deboer2005tutorial} and MPPI~\cite{williams2017mppi} refine the candidates through repeated rounds of sampling and scoring, and they typically run a fixed number of rounds that is expected to yield a high-quality plan.
Because every round evaluates a batch of candidates with the world model, this number also determines most of the computational cost of planning.
However, additional search does not always produce a better plan. As illustrated in Fig.~\ref{fig:tasks}, in a cube-placing task~\cite{park2025ogbench}, a short search succeeds, whereas the default search lowers the predicted cost further but leads the robot to drop the cube.
\emph{The challenge is to decide, on a new task and without success labels or scene resets, when further search is still useful.}

Existing approaches do not resolve this challenge.
A fixed number of rounds is chosen once per model and ignores how reliable the model's predictions are on the task at hand, while tuning it per task requires success labels or resets that a deployed robot does not have.
Label-free stopping rules, such as stopping once the predicted gain converges~\cite{zhang2026knowing}, judge progress with the same imperfect cost estimates that guide the search~\cite{gao2023scaling}.
Errors shared equally by all candidates leave their ranking unchanged, but differences in error can reverse it.
As the predicted improvements shrink over successive rounds, these differences can outweigh them and make a worse plan look better~\cite{smith2006optimizer}.
Since the selected candidates guide the next round of sampling, a persistent underestimation can repeatedly bias the search toward such apparently low-cost plans~\cite{boney2019regularizing}.
As a result, the predicted cost keeps falling while execution worsens, and a rule that monitors the predicted cost keeps searching.

\begin{figure*}[!t]
\centering
\includegraphics[width=0.94\textwidth]{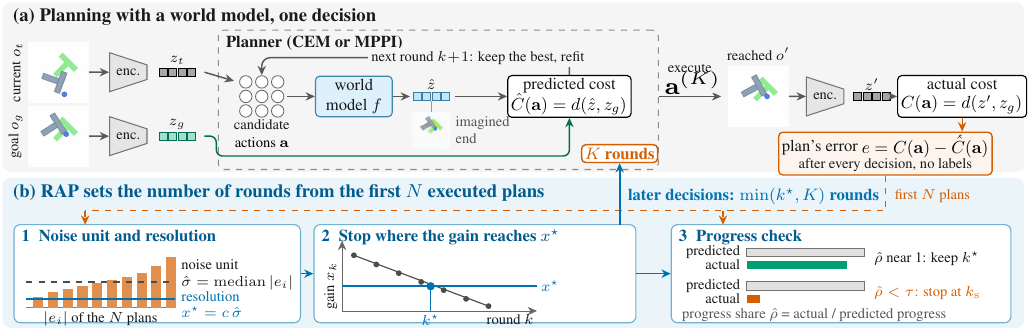}
\caption{\textbf{RAP sets how many rounds a world-model planner runs, using only the plans that the robot executes.} (a)~The planner refines candidate actions for $K$ rounds by the predicted cost. After execution, the same distance on the reached image gives the actual cost, and the gap between the two costs is the plan's error. (b)~The procedure in Section~\ref{sec:reading} uses the first $N$ executed plans to estimate the noise unit $\hat\sigma$, the typical plan's error, and the resolution $x^\star=c\,\hat\sigma$ with a transferred coefficient $c$ (step~1). RAP stops where the predicted gain per round reaches $x^\star$ (step~2), or after $k_{\mathrm s}$ rounds when little of the predicted progress is real (step~3).}
\label{fig:method}
\end{figure*}

We therefore introduce Resolution-Aware Planning (RAP), which stops search once a round's predicted cost reduction falls below the model's estimated \emph{cost resolution}.
Motivated by the notion of measurement resolution~\cite{jcgm2012vim}, we define the cost resolution as the predicted-gain level at which an additional round has zero expected actual gain.
Below this level, a predicted improvement is more likely to reflect an error difference than a real improvement, which is why searching further no longer helps.
RAP estimates the resolution from the \emph{cost prediction error}, the gap between an executed plan's actual and predicted costs, which the robot observes for every plan it executes anyway.
It scales the typical error magnitude by a coefficient calibrated on world models with other image encoders, yielding a stopping criterion analogous to noise-based early stopping~\cite{morozov1966functional,mahsereci2017early} that requires no target-task success labels or scene resets.
In addition, a progress check limits the search to a short budget when executed plans realize little of their predicted progress, a failure that the gain threshold alone cannot detect (Fig.~\ref{fig:method}).

\begin{figure}[t]
\centering
\includegraphics[width=\linewidth]{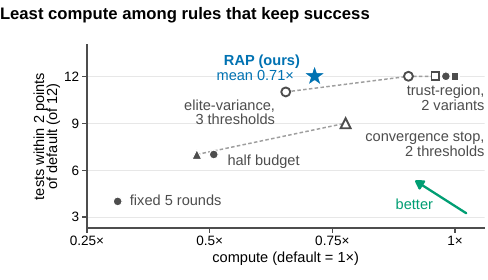}
\caption{\textbf{Among the label-free stopping rules that keep success in all 12 closed-loop budget tests, RAP uses the least compute.} Tests: three LeWM tasks at four budgets from 30 to 10 rounds. Each point plots mean compute against the tests that stay within 2 points of the default success; dashed lines join other thresholds of a rule (hollow) or the trust-region test on the round count.}
\label{fig:tradeoff}
\end{figure}

We evaluate RAP on four world models, LeWM~\cite{maes2026lewm}, DINO-WM~\cite{zhou2025dinowm}, JEPA-WM~\cite{terver2026jepawms}, and the video-generation model NWM~\cite{bar2025nwm}, with both CEM and MPPI.
The tasks range from pushing~\cite{florence2021ibc,chi2023diffusionpolicy} and 3D Meta-World reaching~\cite{yu2020metaworld} to kitchen reaching in RoboCasa~\cite{nasiriany2024robocasa} and real-world navigation~\cite{shah2021recon,karnan2022scand}.
On tasks where further search offers little benefit, RAP reduces computation, and on tasks where longer search is harmful, it improves success.
Figure~\ref{fig:tradeoff} compares RAP with other label-free stopping rules~\cite{zhang2026knowing,conn2000trust,deboer2005tutorial} across 12 closed-loop budget tests, where RAP uses the least computation among the rules that keep success comparable to the default at every tested budget.

Our main contributions are summarized as follows:

\begin{itemize}[leftmargin=*,nosep]
\item We show across four world models that additional search can worsen planning outcomes despite further reductions in predicted cost and greater computational effort.
\item We analyze how prediction errors that persist across rounds can make deeper search harmful, and test this mechanism through controlled error injections.
\item We introduce RAP, a label-free stopping rule whose gain threshold, normalized by the observed cost prediction error scale, transfers between two image-encoder families.
\item RAP reduces computation where additional search offers little benefit and improves success in settings where longer search is harmful.
\end{itemize}

\section{Related Work}
\label{sec:related}

\noindent\textbf{Model exploitation.}
Search can exploit errors in learned evaluators~\cite{smith2006optimizer,gao2023scaling}, including dynamics models used by policies and trajectory optimizers~\cite{kurutach2018model,boney2019regularizing,bhamidipaty2026exploitable}.
Short rollouts and uncertainty penalties mitigate this problem~\cite{janner2019trust,yu2020mopo,kidambi2020morel}.
RAP adjusts the search budget using observed cost prediction errors while retaining the original scoring function.

\medskip
\noindent\textbf{Stopping and execution feedback.}
Early stopping uses a given noise level~\cite{morozov1966functional} or estimates it from training gradients~\cite{mahsereci2017early}.
Trust-region methods compare actual and predicted improvement~\cite{conn2000trust}, and AdaReP uses execution discrepancies to decide when to replan~\cite{cheng2026adarep}.
RAP uses execution feedback to set the number of search rounds.

\medskip
\noindent\textbf{Concurrent work.}
Concurrent studies report declining success despite improving predicted costs~\cite{zhang2026knowing}, fewer certifiable elite decisions in later CEM rounds~\cite{anon2026certifying}, and deteriorating latent-space rankings~\cite{anon2026resolution}.
Other studies distinguish persistent from redrawn errors~\cite{anon2026notall,song2026dithered} or certify planning budgets from target-task outcomes~\cite{li2026sufficientplan}.
RAP requires no additional learned scorer, target-task success labels, or target-task resets.
Its stopping threshold scales with observed cost prediction errors, using a coefficient calibrated on source settings from other encoder families.
Appendix~\ref{supp:related_extended} expands this discussion.
\section{Methodology}
\label{sec:method}

RAP adapts the search budget to the reliability of the world model's predicted improvements.
We first introduce the planning setting and relate the predicted and actual gains of a search round (Sec.~\ref{sec:setting}).
We then show which kinds of prediction error make further search harmful and define the gain threshold below which this happens (Sec.~\ref{sec:law_structure}).
Finally, we describe how RAP estimates this threshold from execution feedback and uses it to stop the search (Sec.~\ref{sec:reading}).

\subsection{Preliminaries}
\label{sec:setting}\label{sec:resolution_analysis}

This subsection introduces the planning setting and the notation used throughout the paper, and then derives how the actual gain of a search round relates to its predicted gain.

\noindent\textbf{Planning with a world model.}
Let $z_t$ and $z_g$ denote the encoded current and goal images, and let a candidate plan be the action sequence $\mathbf a=(a_t,\ldots,a_{t+H-1})$ over horizon $H$.
The world model $f$ predicts the latent state reached by $\mathbf a$, and the planner scores the plan by its \emph{predicted goal cost}
\begin{equation}
    \hat C(\mathbf a)=d\big(f(z_t,\mathbf a),z_g\big),
    \label{eq:predicted_cost}
\end{equation}
where $d$ is the planner's distance in visual feature space.
The cross-entropy method (CEM)~\cite{deboer2005tutorial} refines candidates over rounds $k=1,\ldots,K$: each round samples sequences from a Gaussian, scores them with Eq.~\eqref{eq:predicted_cost}, and refits the Gaussian to the lowest-cost candidates.
The proposal $\mathbf a^{(k)}$ after round $k$ is the mean of the refitted Gaussian, and the same budget question applies to the iterations of MPPI~\cite{williams2017mppi}.

\noindent\textbf{Cost prediction error.}
\phantomsection\label{sec:effects}%
After a plan is executed, encoding the observed image $z^{\mathrm{obs}}(\mathbf a)$ with the same encoder, goal, and distance gives the \emph{actual goal cost} $C(\mathbf a)=d\big(z^{\mathrm{obs}}(\mathbf a),z_g\big)$\phantomsection\label{eq:actual_cost}, and their difference is the \emph{cost prediction error} of the plan
\begin{equation}
    e(\mathbf a)=C(\mathbf a)-\hat C(\mathbf a).
    \label{eq:cost_prediction_error}
\end{equation}
A positive $e(\mathbf a)$ indicates an overly optimistic prediction.
When only a prefix of a plan is executed, both costs refer to the end of that prefix.

\noindent\textbf{Predicted and actual gain of a round.}
For two successive proposals planned from the same state, the \emph{predicted gain} $\hat r_k=\hat C(\mathbf a^{(k-1)})-\hat C(\mathbf a^{(k)})$\phantomsection\label{eq:predicted_gain} is available during search, whereas the \emph{actual gain} $r_k=C(\mathbf a^{(k-1)})-C(\mathbf a^{(k)})$\phantomsection\label{eq:actual_gain} is not, because the robot executes only the final plan.
With $\delta_k=e(\mathbf a^{(k)})-e(\mathbf a^{(k-1)})$ the increase in prediction error between the two proposals,
\begin{equation}
    r_k=\hat r_k-\delta_k .
    \label{eq:gain_error_identity}
\end{equation}
An extra round therefore helps only when its predicted gain exceeds the increase in prediction error, and an error shared equally by both proposals cancels in $\delta_k$.

\subsection{Error types and the cost resolution}
\label{sec:law_structure}

This subsection analyzes when further search becomes harmful.
We distinguish three kinds of prediction error, show which of them can make the increase in error $\delta_k$ outweigh the predicted gain $\hat r_k$, and derive the gain threshold, the cost resolution, below which an additional round is expected to hurt.
This threshold is the quantity that RAP estimates in Sec.~\ref{sec:reading}.

\noindent\textbf{Three kinds of error.}
Whether $\delta_k$ outweighs $\hat r_k$ depends on how prediction errors behave across candidates and rounds.
A \emph{shared error} shifts all predicted costs of a decision equally and cancels in every comparison.
A \emph{redrawn error} changes whenever a plan is scored, and under a Gaussian elite-selection model it reduces the expected gain of a selection without reversing its sign.
A \emph{persistent error}, in contrast, stays with a plan and repeatedly favors the candidates whose cost is underestimated, which can make additional search harmful.

\noindent\textbf{Onset of harmful search.}
The following proposition characterizes when persistent error makes further search harmful, and Appendix~\ref{supp:law} gives the proof.

\begin{proposition}[Onset of harmful search]
\label{prop:onset}
Let $\bar\delta(q)$ be the expected error increase at predicted gain $q>0$.
Suppose $\bar\delta(q)=(1-\rho)q+\lambda g(q)$, where $\rho\in(0,1]$, $\lambda>0$, $g(q)>0$, and $g(q)/q$ strictly decreases with $q$.
If a threshold $\hat r^\star>0$ satisfies $g(\hat r^\star)/\hat r^\star=\rho/\lambda$, expected actual gain is positive above $\hat r^\star$, zero at it, and negative below it.
\end{proposition}

\noindent We call $\hat r^\star$ the \emph{cost resolution}: below it, a predicted improvement is more likely to reflect an error difference than a real one.
Here, $\rho$ is the realized fraction of predicted gain and $\lambda$ scales the persistent error.
A lower $\rho$ or a higher $\lambda$ raises the resolution and moves the stopping round earlier, and when $\rho$ is very small, most predicted progress is unreal regardless of the gain.
These two cases motivate the two parts of RAP below.

\subsection{Resolution-Aware Planning}
\label{sec:reading}\label{sec:selection_main}

This subsection details Resolution-Aware Planning (RAP), which estimates the cost resolution of Sec.~\ref{sec:law_structure} from execution feedback and uses it to set the search budget.
We first explain the design idea, then describe the three steps that set the budget, and finally present a per-decision form that updates the budget during a task.

\noindent\textbf{Design idea.}
The resolution cannot be measured directly on the target task, because doing so would require executing alternative plans from the same state.
What the robot does observe is the prediction error of every plan it executes.
RAP therefore estimates the resolution as a multiple of the typical observed error and stops the search once the predicted gain falls below it.
Because this threshold cannot detect a model whose predicted progress is largely unreal (small $\rho$), RAP adds a check of how much predicted progress executed plans actually achieve.
For the first $N$ decisions, the planner runs its default budget $K$, records the predicted gain of every round, and, after execution, records the cost prediction error and the progress toward the goal.
Three steps then set the budget for the remaining decisions (Fig.~\ref{fig:method}b).

\noindent\textbf{Step 1: estimate the error scale and the resolution.}
The \emph{error scale} is the median absolute prediction error of the $N$ executed plans,
\begin{equation}
    \hat\sigma=\operatorname{median}_{i=1,\ldots,N}|e(\mathbf a_i)|,
    \label{eq:error_scale}
\end{equation}
where the median keeps the estimate stable when a few executions produce unusually large errors.
RAP estimates the resolution as
\begin{equation}
    \hat r^\star=c\,\hat\sigma,
    \label{eq:resolution_estimate}
\end{equation}
where the dimensionless coefficient $c$ is calibrated before deployment on source settings with other image-encoder families.
In these settings, simulator resets permit measuring the actual gains of alternative plans, and we transfer the geometric mean of each setting's fitted resolution divided by its error scale.
The target encoder family is excluded, which ensures that no target-task information enters $c$.

\noindent\textbf{Step 2: convert the resolution into a search budget.}
To fix the budget in advance, RAP predicts the round at which the gain reaches $\hat r^\star$.
The mean predicted gain $\overline{\hat r}_k$ over the $N$ decisions follows an approximately linear trend on log--log axes after the initial CEM rounds, and RAP fits
\begin{equation}
    \overline{\hat r}_k\;\approx\;\hat\sigma\,\Big(\frac{k}{k_{\mathrm a}}\Big)^{-\gamma},
    \label{eq:decay}
\end{equation}
where $k_{\mathrm a}$ is the median first round at which a decision's gain falls below $\hat\sigma$ and $\gamma$ is the fitted decay exponent.
Setting the fitted gain equal to $\hat r^\star$ gives the stopping round
\begin{equation}
    k^\star=k_{\mathrm a}\Big(\frac{\hat\sigma}{\hat r^\star}\Big)^{1/\gamma}
    =k_{\mathrm a}\,c^{-1/\gamma},
    \label{eq:depth}
\end{equation}
which later decisions use, capped at $K$.
A noninteger $k^\star$ is realized by randomly choosing between the two adjacent allowed counts with the matching expected count.
If $k^\star\ge K$, the gain does not decay ($\gamma\le0$), or at least half of the decisions are already below $\hat\sigma$ in round~1, RAP keeps $K$ before applying Step~3.

\noindent\textbf{Step 3: check whether predicted progress is realized.}
For plan $\mathbf a_i$, let $C_i^{\mathrm{pre}}$ be the goal cost of the image observed before execution.
The \emph{progress share} compares the observed with the predicted progress,
\begin{equation}
    \hat\rho=
    \frac{\operatorname{median}_{i}\big[C_i^{\mathrm{pre}}-C(\mathbf a_i)\big]}
    {\operatorname{median}_{i}\big[C_i^{\mathrm{pre}}-\hat C(\mathbf a_i)\big]},
    \label{eq:progress}
\end{equation}
and estimates the realized fraction $\rho$ of Proposition~\ref{prop:onset}.
When $\hat\rho$ falls below a threshold $\tau$, the model's predicted improvements are largely unreal, and RAP limits the search to a short budget $k_{\mathrm s}$,
\begin{equation}
    k^\star\leftarrow\min(k^\star,k_{\mathrm s}).
    \label{eq:progress_cap}
\end{equation}

\noindent\textbf{Updating the budget at each decision.}
To adapt to changes within a task, a per-decision form updates $\hat\sigma$ and $\hat\rho$ from the most recently executed plan before each decision.
When $\hat\rho\ge\tau$, it stops the search at the first round whose predicted gain falls below $\hat r^\star$, and otherwise it runs the short search, always capped by $K$.
For stochastic world models, a related extension allocates additional rollouts to candidates that remain competitive under rollout noise.

\section{Experiments}
\label{sec:experiments}

\begin{table*}[t]
\centering
\caption{\textbf{Grey cells lose the default success; among the rules that keep it in all 12 closed-loop budget tests, RAP uses the least compute in every setting.} $\Delta$: success change from the default in points (default row: success in \%; RAP + MPPI: change from MPPI on the same starts); Comp.: forward passes per decision relative to the default. Grey: over 2 points below the default in this setting at this or a smaller budget (Fig.~\ref{fig:tradeoff}). Last three columns, over the 12 tests: largest drop, tests kept within 2 points, and mean compute; bold: least compute among rules that keep all 12. Stop set by: the part of RAP that sets the stop (Sec.~\ref{sec:reading}). Best fixed rounds: the most successful fixed round count read on the test starts, chosen with test labels. On PointMaze and Wall the predicted gain stays above the resolution through all 10 rounds. For this reason, RAP keeps the budget and repeats the default plans (0.0, 1.00), while every early stop loses 8 to 16 points (Supp. Table~\ref{tab:deep_pays}); DINO-WM PushT, PointMaze, and Wall plan once per start, which means that the trust-region check never runs.}
\label{tab:rap_main}
\footnotesize
\setlength{\tabcolsep}{1.85pt}
\renewcommand{\arraystretch}{1.0}
\newcommand{\bst}[1]{\textbf{#1}}
\newcommand{\gr}[1]{\textcolor{muted!70}{#1}}
\newcommand{\grp}[1]{\multicolumn{20}{@{}l}{\textit{#1}}}
\resizebox{\textwidth}{!}{%
\begin{tabular}{@{}l cc@{\hspace{3.5pt}}cc@{\hspace{3.5pt}}cc @{\hspace{5.5pt}} cc@{\hspace{3.5pt}}cc@{\hspace{3.5pt}}cc @{\hspace{5.5pt}} cc@{\hspace{3.5pt}}cc @{\hspace{5.5pt}} ccc@{}}
\toprule
 & \multicolumn{6}{c}{More search hurts} & \multicolumn{6}{c}{Plateau} & \multicolumn{4}{c}{More search helps} & \multicolumn{3}{c}{12 closed-loop tests} \\
\cmidrule(lr){2-7}\cmidrule(lr){8-13}\cmidrule(lr){14-17}\cmidrule(l){18-20}
 & \multicolumn{2}{c}{\shortstack{LeWM\\Cube}} & \multicolumn{2}{c}{\shortstack{JEPA-WM\\Meta-World Reach}} & \multicolumn{2}{c}{\shortstack{DINO-WM\\RoboCasa}} & \multicolumn{2}{c}{\shortstack{LeWM\\PushT}} & \multicolumn{2}{c}{\shortstack{LeWM\\Reacher}} & \multicolumn{2}{c}{\shortstack{DINO-WM\\PushT}} & \multicolumn{2}{c}{\shortstack{DINO-WM\\PointMaze}} & \multicolumn{2}{c}{\shortstack{DINO-WM\\Wall}} & Worst & Kept & Comp. \\
\cmidrule(lr){2-3}\cmidrule(lr){4-5}\cmidrule(lr){6-7}\cmidrule(lr){8-9}\cmidrule(lr){10-11}\cmidrule(lr){12-13}\cmidrule(lr){14-15}\cmidrule(lr){16-17}
Method & $\Delta$ & Comp. & $\Delta$ & Comp. & $\Delta$ & Comp. & $\Delta$ & Comp. & $\Delta$ & Comp. & $\Delta$ & Comp. & $\Delta$ & Comp. & $\Delta$ & Comp. & drop$\downarrow$ & $\uparrow$ & $\downarrow$ \\
\midrule
\grp{Fixed budget} \\
Default budget & 71.8 & 1.00 & 48.0 & 1.00 & 74.1 & 1.00 & 87.1 & 1.00 & 85.6 & 1.00 & 82.1 & 1.00 & 81.2 & 1.00 & 66.6 & 1.00 & ref. & ref. & 1.00 \\
Half budget & +0.2 & 0.50 & +2.5 & 0.53 & +5.1 & 0.53 & \gr{+1.1} & \gr{0.50} & \gr{+0.9} & \gr{0.50} & \gr{$-$1.2} & \gr{0.50} & \gr{$-$8.2} & \gr{0.50} & \gr{$-$16.2} & \gr{0.50} & \gr{15.1} & \gr{7/12} & \gr{0.51} \\
Fixed 5 rounds & +2.4 & 0.17 & +10.0 & 0.33 & +1.2 & 0.33 & \gr{$-$18.0} & \gr{0.17} & \gr{$-$8.9} & \gr{0.17} & \gr{$-$21.2} & \gr{0.17} & \gr{$-$8.2} & \gr{0.50} & \gr{$-$16.2} & \gr{0.50} & \gr{19.1} & \gr{4/12} & \gr{0.31} \\
\grp{Label-free stopping rules} \\
Convergence stop~\cite{zhang2026knowing} & +2.0 & 0.31 & +9.5 & 0.43 & +2.4 & 0.34 & \gr{$-$1.3} & \gr{0.32} & \gr{$-$3.6} & \gr{0.18} & \gr{$-$9.4} & \gr{0.24} & \gr{$-$10.0} & \gr{0.73} & \gr{$-$13.6} & \gr{0.66} & \gr{4.2} & \gr{7/12} & \gr{0.47} \\
Trust-region stop~\cite{conn2000trust} & 0.0 & 1.00 & \gr{$-$48.0} & \gr{1.00} & \gr{$-$60.8} & \gr{1.00} & $-$1.3 & 1.00 & $-$1.8 & 1.00 & 0.0 & 1.00 & 0.0 & \bst{1.00} & 0.0 & \bst{1.00} & 2.0 & \bst{12/12} & 1.00 \\
Elite-variance stop~\cite{deboer2005tutorial} & +2.0 & 0.89 & +12.5 & 0.52 & +0.8 & 0.98 & +1.8 & 0.95 & $-$1.8 & 0.94 & +0.3 & 0.97 & \gr{$-$11.8} & \gr{0.35} & \gr{$-$11.8} & \gr{0.63} & 1.8 & \bst{12/12} & 0.98 \\
\rowcolor{rapbg} \textbf{RAP (ours)} & +2.0 & \bst{0.27} & \bst{+15.5} & \bst{0.43} & +2.7 & \bst{0.35} & $-$0.9 & \bst{0.43} & +2.2 & \bst{0.52} & $-$0.7 & \bst{0.59} & 0.0 & \bst{1.00} & 0.0 & \bst{1.00} & \bst{0.9} & \bst{12/12} & \bst{0.71} \\
\quad\textit{stop set by} & \multicolumn{2}{c}{\textit{check}} & \multicolumn{2}{c}{\textit{per decision}} & \multicolumn{2}{c}{\textit{per decision}} & \multicolumn{2}{c}{\textit{decay}} & \multicolumn{2}{c}{\textit{decay}} & \multicolumn{2}{c}{\textit{decay}} & \multicolumn{2}{c}{\textit{budget}} & \multicolumn{2}{c}{\textit{budget}} & & & \\
\textbf{RAP} + restarts & +2.9 & 1.00 & +10.8 & 1.00 & +2.2 & 1.00 & 0.0 & 1.00 & +0.9 & 1.00 & +1.4 & 1.00 & 0.0 & 1.00 & 0.0 & 1.00 & 0.4 & 12/12 & 1.00 \\
\grp{MPPI planner} \\
MPPI, default iterations~\cite{williams2017mppi} & $-$0.5 & 1.00 & \gr{$-$5.1} & \gr{1.00} & \gr{$-$3.1} & \gr{1.00} & +1.8 & 1.00 & $-$0.3 & 1.00 & +1.7 & 1.00 & \gr{$-$6.4} & \gr{1.00} & \gr{$-$7.9} & \gr{1.00} & 1.3 & 12/12 & 1.00 \\
\rowcolor{rapbg} \textbf{RAP + MPPI (ours)} & +3.6 & 0.27 & \gr{$-$12.8} & \gr{0.36} & \gr{$-$8.5} & \gr{0.35} & \gr{$-$1.3} & \gr{0.39} & +0.2 & 0.62 & +0.2 & 0.64 & 0.0 & 1.00 & 0.0 & 1.00 & \gr{2.3} & \gr{11/12} & \gr{0.70} \\
\grp{Round count chosen on test labels (reference)} \\
Best fixed rounds, test labels & +2.4 & 0.17 & +14.0 & 0.20 & +5.1 & 0.53 & +1.1 & 0.50 & +0.9 & 0.50 & 0.0 & 1.00 & 0.0 & 1.00 & 0.0 & 1.00 & 0.0 & 12/12 & 0.65 \\
\bottomrule
\end{tabular}}

\end{table*}

Our experiments address four questions.
(1)~Does additional search lower success, and why (Secs.~\ref{sec:phenomenon} and~\ref{sec:case_study})?
(2)~Does the kind of prediction error decide whether deeper search is harmful, as Proposition~\ref{prop:onset} predicts (Sec.~\ref{sec:law_evidence})?
(3)~Does RAP keep the default success with less computation than other label-free stopping rules (Sec.~\ref{sec:main_comparison})?
(4)~Does RAP transfer to another planner and to real-world data, and is each of its components necessary (Secs.~\ref{sec:other_planners} and~\ref{sec:ablation})?

\subsection{Experimental setup}
\label{sec:setup}\label{sec:experimental_setup}

\noindent\textbf{Settings.}
To cover both situations that motivate RAP, the main comparison uses four settings in which extra rounds either lower success or add only compute.
LeWM~\cite{maes2026lewm} plans on Cube~\cite{park2025ogbench}, PushT~\cite{florence2021ibc,chi2023diffusionpolicy}, and Reacher~\cite{tassa2018dmcontrol} with 450 new starts per task, and DINO-WM~\cite{zhou2025dinowm} plans on PushT with 3{,}000 recorded single-plan starts.
All four settings run CEM at the release's default of 30 rounds.
In DINO-WM's PointMaze~\cite{fu2020d4rl} and Wall~\cite{zhou2025dinowm}, every one of the default 10 rounds still improves the plan.
JEPA-WM~\cite{terver2026jepawms} plans in two Meta-World reaching tasks~\cite{yu2020metaworld}, Reach and Reach-Wall (reaching past a wall), with 200 episodes each.
DINO-WM reaches in the RoboCasa kitchen scenes~\cite{nasiriany2024robocasa}, and both run in closed loop with a default budget of 15 rounds.

\noindent\textbf{Transfer and metrics.}
To test transfer, we add MPPI~\cite{williams2017mppi} at each setting's default iteration count (30 in the stable-worldmodel library and the released JEPA-WMs planner elsewhere, with RoboCasa's sampling spread and action bounds taken from its default CEM) and NWM~\cite{bar2025nwm} on RECON~\cite{shah2021recon} and SCAND~\cite{karnan2022scand}.
Success follows each benchmark's definition, and NWM is scored by the absolute trajectory error (ATE) of its evaluation~\cite{bar2025nwm}.
Compute counts world-model forward passes per decision relative to the default (9{,}000 in the four main settings).

\noindent\textbf{Baselines.}
On the same starts and seeds, we compare RAP with fixed five rounds, half the budget, MPPI at its default budget, and three label-free stopping rules.
The three rules are a convergence stop on the predicted gain~\cite{zhang2026knowing}, a trust-region stop on the ratio of actual to predicted decrease~\cite{conn2000trust}, and an elite-variance stop, which ends CEM once its sampling distribution has nearly degenerated~\cite{deboer2005tutorial}.
As a reference that uses test labels, Table~\ref{tab:rap_main} gives the best fixed round count in each setting.
RAP uses $N=20$ plans, fits the decay from round 3, and sets $\tau=0.1$ and $k_{\mathrm s}=8$ on every task (Sec.~\ref{sec:reading}), chosen on development starts of the injected errors without any Cube result.
The fraction $c$ is 0.018 for LeWM and 0.011 for DINOv2-based world models~\cite{oquab2024dinov2}, each measured on world models with another encoder.

\subsection{Effect of the number of rounds}
\label{sec:phenomenon}\label{sec:when_hurts}\label{sec:cause_test}\label{sec:truth_dose}
\begin{figure}[t]
\centering
\includegraphics[width=\linewidth]{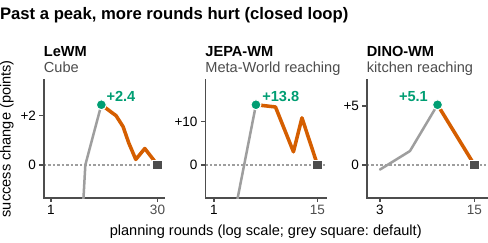}
\caption{\textbf{Past a peak, more planning rounds lower closed-loop success.} Change in success from the default number of rounds (points) for LeWM on Cube, JEPA-WM~\cite{terver2026jepawms} on Meta-World~\cite{yu2020metaworld} reaching (two tasks), and DINO-WM on RoboCasa reaching.}
\label{fig:rounds}
\end{figure}

\begin{figure}[!t]
\centering
\includegraphics[width=\columnwidth]{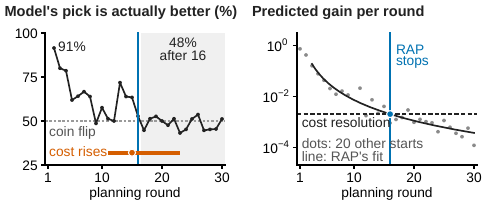}
\caption{\textbf{Over 50 test starts, the model's choice falls to a coin flip after round 16, and the mean actual cost starts to rise at round 15.} DINO-WM PushT with CEM, where the plan of every round is executed from the same start. Orange: the round at which the mean actual cost starts to rise, with its bootstrap interval over starts~\cite{efron1979bootstrap}.}
\label{fig:all_starts}
\end{figure}

We first verify the phenomenon that motivates this work, namely that additional rounds can lower success.
To this end, we run each planner with every round count up to its default budget on the same starts and record the success rate, and on DINO-WM PushT we also execute the plan of every round from the same start.
Success peaks before the default budget in closed loop on Cube, in Meta-World reaching, and in kitchen reaching (Fig.~\ref{fig:rounds}), and with MPPI on Cube.
In closed-loop kitchen reaching, eight rounds succeed on 202 of 255 episodes and the default 15 on 189.

Late rounds pick the worse plan about as often as the better one.
Over 50 DINO-WM PushT test starts, the candidate that the model predicts to be better is better in 91\% of the round-2 comparisons and in 48\% after round 16, and the mean actual cost starts to rise at round 15 (Fig.~\ref{fig:all_starts}).

On Cube, fewer rounds rescue more starts than they lose: over 3{,}450 test starts, five rounds solve 145 starts that the default misses and miss 86 that it solves.

The default plans fail in a way that the planner's own cost does not show.
In 30 of the 33 rescued starts that end with the cube pushed away and replay exactly, the default plan opens the gripper with the cube in the air (Fig.~\ref{fig:tasks}).

\subsection{Case study: one PushT start}
\label{sec:case_study}
\begin{figure}[!t]
\centering
\includegraphics[width=\columnwidth]{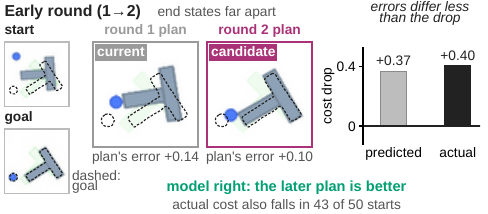}
\caption{\textbf{Early in the search, the plan that the model predicts to be better is better.} One DINO-WM~\cite{zhou2025dinowm} PushT start, where the plan of every round is executed from the same start, and frames show its end state (faded green T: drawn by the simulator).}
\label{fig:case_early}
\end{figure}
\begin{figure}[!t]
\centering
\includegraphics[width=\columnwidth]{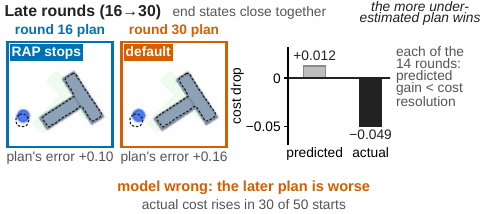}
\caption{\textbf{Late in the search, the plan that the model predicts to be better is worse.} The start of Fig.~\ref{fig:case_early}. The plan's error grows by 0.06, more than the predicted drop of 0.012. As a result, the actual cost rises by 0.049, and RAP stops at round 16.}
\label{fig:case_late}
\end{figure}

Aggregate success rates show that late rounds can hurt but not how a single comparison goes wrong.
We therefore follow one DINO-WM PushT start through the search to show how the comparison of two plans goes wrong.
DINO-WM plans a push with CEM over 30 rounds, and we execute the plan of every round from the same start.
Early in the search, the model's choice is right: the round-2 plan is predicted to lower the cost by 0.37 and lowers the actual cost by 0.40, because the two plans' errors, $+0.14$ and $+0.10$, differ by less than the predicted drop (Fig.~\ref{fig:case_early}).
Late in the search, the model's choice is wrong: the round-30 plan is predicted to lower the cost by 0.012 below the round-16 plan, but its error is larger by 0.06. Therefore, the actual cost rises by 0.049 (Fig.~\ref{fig:case_late}).
All predicted gains after round 16 lie below the cost resolution. Hence, RAP stops at round 16.
\subsection{Effect of each kind of error}
\label{sec:law_evidence}
\begin{figure*}[t]
\centering
\includegraphics[width=\textwidth]{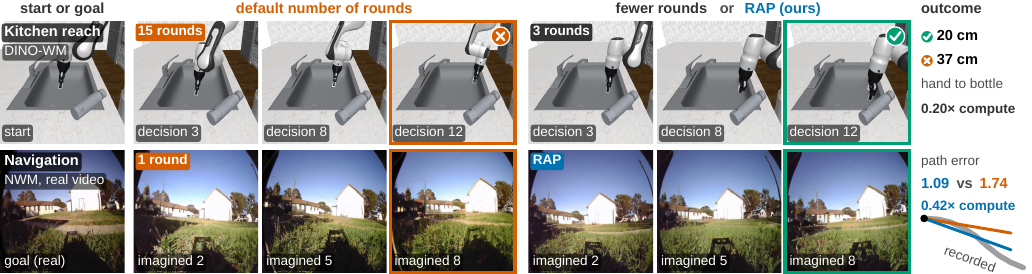}
\caption{\textbf{On the same start, the default search picks plans that the model underestimates, while fewer rounds reach the goal.} Rows run left to right in time, and the last column gives the end distance (check: right-hand run; cross: default) and the right-hand run's compute relative to the default. Navigation: imagined views on a real recording, where RAP repeats fewer rollouts than NWM's default.}
\label{fig:visual}
\end{figure*}

\begin{figure}[!t]
\centering
\includegraphics[width=\linewidth]{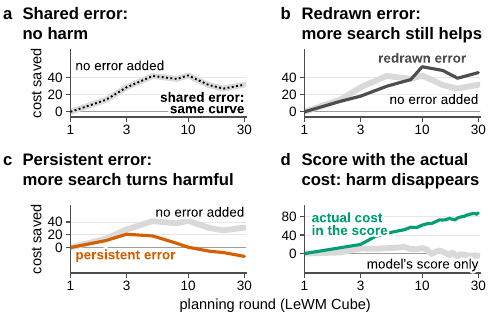}
\caption{\textbf{Only a persistent error makes deeper search harmful.} Actual cost saved by $k$ rounds over one round on LeWM Cube, with (colored) and without (grey) an added error: (a)~one offset for all plans, (b)~noise redrawn at each scoring, (c)~one fixed error per plan, and (d)~scoring with the actual (green) or predicted (grey) cost.}
\label{fig:law}
\end{figure}

Proposition~\ref{prop:onset} attributes harmful late rounds to persistent errors rather than to shared or redrawn ones.
To test this attribution, we add one kind of error at a time to the score of LeWM's Cube planner, with the planner, starts, and seeds fixed (Fig.~\ref{fig:law}a--c).
As predicted, a shared error leaves the curve of actual cost unchanged, a persistent error turns the late rounds into losses, and redrawn noise of up to one noise unit only makes each round gain less, moving the best round count from 5 to 20 (from 15 to 30 on DINO-WM PushT).
Conversely, scoring candidates with the actual cost removes the harm of deeper search, raising the realized share of predicted gain over the last 5 rounds from $-0.07$ to 1.04 (Fig.~\ref{fig:law}d).

We then check the two signals that RAP relies on.
For the gain threshold, the transferred resolution predicts the sign of the actual gain between adjacent allowed round counts on 42 of the 44 steps of the four main settings, against 34 when every gain is treated as real (117 of 167 against 93 over all 13 settings with per-round records).
\phantomsection\label{sec:persistent}%
For the progress check, we add a fixed smooth or quadratic error, at two strengths, to DINO-WM's predicted cost on PushT. These errors more than halve the default's success while keeping the predicted gain above the resolution, and the gain threshold alone would therefore run the full budget. The progress check detects that under 5\% of the predicted progress is real in three of the four conditions and stops after the short search, recovering 13 to 34 points with 0.27 of the default compute.

\subsection{Comparison with label-free rules}
\label{sec:main_comparison}

We compare RAP with the label-free stopping rules in 12 closed-loop budget tests, which combine three LeWM settings with four round limits on the same starts and seeds.
Among these rules, only RAP keeps the default success in every test while cutting the compute, using 29\% less on average and succeeding on 4{,}432 of 5{,}400 start--budget combinations against 4{,}398 for the default (Table~\ref{tab:rap_main}).
The other rules either lose success in some tests or save almost no compute, and moving their thresholds only slides them along this trade-off: the elite-variance stop keeps all 12 tests at 0.90 of the compute, whereas a stricter convergence stop keeps 9 at 0.78 (Fig.~\ref{fig:tradeoff}).

The two parts of RAP account for its savings in different settings.
\phantomsection\label{sec:reinvest}%
On Cube, the first executed plans realize only 3.5\% to 5.1\% of their predicted progress, and the progress check stops the search after eight rounds, which raises success from 69.1\% to 70.5\% over 3{,}450 starts.
On PushT, Reacher, and DINO-WM PushT, the decay of the gain sets the stopping round at 13 to 18 rounds, with 41\% to 57\% fewer passes and success within one point of the default or above it.
On Meta-World, where the best round count changes between decisions, RAP estimates before every decision and succeeds on 127 of 200 Reach episodes against 96 for the default with 0.43 of the passes.
\phantomsection\label{sec:budget}\label{sec:deep_pays}%
Conversely, where every round still pays, as on PointMaze and Wall with a budget of 10 rounds, the gain reaches the resolution only after the last round and RAP keeps the full budget and the default success (Supp. Table~\ref{tab:deep_pays}).
\phantomsection\label{sec:attribution}

\subsection{Transfer to MPPI and real-world navigation}
\label{sec:other_planners}

\begin{table}[t]
\centering
\caption{\textbf{Every part of RAP is needed.} Indented rows remove one part; 450 starts per task; red: lost saving or a loss over 2 points.}
\label{tab:rap_ablation}
\footnotesize
\setlength{\tabcolsep}{1.9pt}
\renewcommand{\arraystretch}{1.0}
\newcommand{\fl}{\cellcolor{red!8}}
\begin{tabular}{@{}l cc cc cc@{}}
\toprule
 & \multicolumn{2}{c}{Cube} & \multicolumn{2}{c}{PushT} & \multicolumn{2}{c}{Reacher} \\
\cmidrule(lr){2-3}\cmidrule(lr){4-5}\cmidrule(l){6-7}
Variant of the rule & $\Delta$S. & Comp. & $\Delta$S. & Comp. & $\Delta$S. & Comp. \\
\midrule
\rowcolor{rapbg} \textbf{RAP, full rule} & $+$2.0 & 0.27 & $-$0.9 & 0.43 & $+$2.2 & 0.52 \\
\quad no progress check & 0.0 & \fl 1.00 & $-$0.9 & 0.43 & $+$2.2 & 0.52 \\
\quad slow decay, $\gamma=0.5$ & $+$2.0 & 0.27 & 0.0 & \fl 1.00 & 0.0 & \fl 1.00 \\
\quad typical decay, $\gamma=2.24$ & $+$2.0 & 0.27 & $+$1.6 & 0.70 & 0.0 & 0.60 \\
\quad one noise unit for all & $+$2.0 & 0.27 & \fl $-$2.2 & 0.37 & $+$2.2 & 0.52 \\
\quad stop at one noise unit & $+$2.0 & 0.27 & \fl $-$27.2 & 0.12 & \fl $-$6.2 & 0.10 \\
\quad replay from 220 resets & $+$2.0 & 0.27 & \fl $-$5.6 & 0.27 & \fl $-$2.7 & 0.29 \\
\bottomrule
\end{tabular}

\end{table}

The previous experiments use CEM in simulation.
To test whether RAP depends on this planner and on simulated observations, we apply it unchanged to MPPI, treating iterations as rounds, and to the video-generation model NWM on recorded real-world navigation queries.
On the three LeWM tasks and DINO-WM PushT, RAP stays within 1.3 points of MPPI's default success or above it with 36\% to 73\% fewer forward passes, and it keeps all 10 iterations on PointMaze and Wall. On Cube, it adds 3.6 points. On Meta-World Reach and RoboCasa, MPPI adds noise scaled by its sampling spread to every executed action. This spread is still wide when RAP stops after about five of the 15 iterations, and RAP + MPPI loses 12.8 and 8.5 points there (Table~\ref{tab:rap_main}).

On the 100 official RECON queries, RAP keeps NWM's default trajectory error (ATE 1.147 against 1.156) with 0.41 of the forward passes.

\subsection{Ablation study}
\label{sec:ablation}

To measure the contribution of each component, we remove or replace one part of RAP at a time on the three LeWM tasks: we drop the progress check, fix the decay exponent instead of fitting it, stop at one noise unit instead of the transferred resolution, and replace the transferred resolution with one measured from 220 scene resets.
Every variant either loses more than 2 points on some task or uses more compute than the full rule (Table~\ref{tab:rap_ablation}).
The decay exponent $\gamma$ sets how much RAP saves on PushT and Reacher, and the progress check sets it on Cube.
The factor $c$ protects success: stopping at one noise unit loses up to 27 points on PushT. Hence, the rounds between one noise unit and the resolution still pay.
Replaying plans from 220 scene resets costs twelve times more executions and still loses success, since its resolution is about four times the transferred one.

\section{Limitations and Conclusion}
\label{sec:limitations}\label{sec:conclusion}

In this work, we introduced RAP to limit harmful search driven by persistent prediction errors.
RAP estimates cost resolution from executed plans and combines this threshold with a progress check.
RAP transfers its calibration coefficient across encoder families, requiring no target-task success labels or scene resets to set the stopping threshold.
Across four world models, RAP saves compute where extra rounds offer little benefit and improves success where they are harmful. RAP depends on goal costs that track task progress, and its fixed short-search budget can miss the best stopping point.
Future work will develop more reliable goal costs under appearance changes and adapt the short-search budget to execution context.
\section*{LLM Usage Statement}

We used large language model tools throughout this project.
Specifically, we used OpenAI Codex and Claude (Anthropic) to assist with code implementation and manuscript editing.
The authors developed the methodology and designed the experiments.
All results come from experiments that we ran, and the authors checked every number and citation in the paper.
The authors reviewed the code and take full responsibility for the paper.
{\small
\bibliographystyle{ieeenat_fullname}
\bibliography{references}
}

\clearpage
\setcounter{figure}{0}\setcounter{table}{0}\setcounter{equation}{0}
\renewcommand{\thetable}{S\arabic{table}}
\renewcommand{\thefigure}{S\arabic{figure}}
\renewcommand{\theequation}{S\arabic{equation}}
\renewcommand{\thealgorithm}{S\arabic{algorithm}}
\newtheorem{theorem}{Theorem}
\newtheorem{lemma}{Lemma}
\newtheorem{corollary}{Corollary}
\renewcommand{\theproposition}{S\arabic{proposition}}
\setcounter{proposition}{0}
\let\suppOrigLabel\label
\renewcommand{\label}[1]{\suppOrigLabel{#1}\suppOrigLabel{S-#1}}
\maketitlesupplementary
\appendix
\section{Overview}
\label{supp:overview}

This supplement follows the order of the main paper.
Section~\ref{supp:related_extended} extends the related work, and Section~\ref{supp:settings} gives the models, planner configurations, starts, and compute accounting of every setting.
Section~\ref{supp:phenomenon} adds controls for the effect of the number of rounds (Sec.~\ref{sec:phenomenon}), and Section~\ref{supp:law} proves Proposition~\ref{prop:onset} and reports the error-injection experiments (Secs.~\ref{sec:law_structure} and~\ref{sec:law_evidence}).
Sections~\ref{supp:rap} to~\ref{supp:other} give the full algorithm of Resolution-Aware Planning (RAP), the protocol of the main table, the ablation, and the results with MPPI and NWM (Secs.~\ref{sec:reading} and~\ref{sec:main_comparison}--\ref{sec:ablation}), and Section~\ref{supp:repro} lists the reproducibility information.

\section{Extended Related Work}
\label{supp:related_extended}

This section expands the connections summarized in the main paper.

\noindent\textbf{Search with an imperfect evaluator.}
Additional computation need not improve an outcome when search relies on imperfect evaluations.
Test-time scaling~\cite{snell2025scaling} can exhibit inverse scaling~\cite{gema2025inverse} or spend unnecessary computation on easy problems~\cite{chen2024overthinking}, and deeper lookahead can become pathological~\cite{nau1983pathology}.
Selecting the best of noisy estimates introduces optimism~\cite{smith2006optimizer}, while excessive optimization of a reward model can reduce the underlying reward~\cite{gao2023scaling,karwowski2024goodhart,moskovitz2024confronting,khalaf2025inference}.
These results motivate accounting for evaluator error when allocating search computation.

\medskip
\noindent\textbf{Exploiting learned dynamics.}
Policies and trajectory optimizers can exploit errors in learned dynamics~\cite{kurutach2018model,boney2019regularizing,bhamidipaty2026exploitable}.
Model-based reinforcement learning addresses this problem through short rollouts or uncertainty penalties~\cite{janner2019trust,yu2020mopo,kidambi2020morel}.
RAP controls the number of optimization rounds while retaining the planner's underlying goal cost function.
Its stopping rule uses discrepancies between predicted and executed outcomes to estimate when additional optimization is unlikely to improve the plan.

\medskip
\noindent\textbf{Adaptive computation and stopping.}
Adaptive computation learns halting decisions~\cite{graves2016adaptive,banino2021pondernet}, and early-exit methods stop when intermediate predictions are sufficiently confident~\cite{teerapittayanon2016branchynet,schuster2022confident}.
Classical early stopping can use a given noise level~\cite{morozov1966functional} or estimate a stopping signal from training gradients~\cite{mahsereci2017early}.
RAP instead obtains the target-task error scale from executed plans and combines a gain threshold with a check of whether execution realizes the predicted progress.

\medskip
\noindent\textbf{Computation in world-model planning.}
Fixed round budgets are common in world-model planning configurations, including CEM-based planners~\cite{deboer2005tutorial,chua2018pets,hafner2019planet} and iCEM, MPPI, TD-MPC2, DINO-WM, V-JEPA~2-AC, and NWM~\cite{pinneri2021icem,williams2017mppi,hansen2024tdmpc2,zhou2025dinowm,assran2025vjepa2,bar2025nwm}.
Metareasoning allocates computation using value estimates or rewards~\cite{russell1991principles,hamrick2017metacontrol}.
Trust-region methods compare actual and predicted decreases~\cite{conn2000trust}, while AdaReP uses prediction--execution discrepancies to decide when to replan~\cite{cheng2026adarep}.
RAP uses execution feedback to choose how many rounds to run within each search.
Its per-task form estimates a budget once, while its per-decision form updates the stopping rule using the most recent execution.
For NWM, the extension allocates additional generated rollouts to candidates that remain competitive under rollout noise.

\medskip
\noindent\textbf{Concurrent work.}
Concurrent studies report declining success despite falling predicted cost~\cite{zhang2026knowing}, fewer certifiable elite decisions~\cite{anon2026certifying}, and declining latent-space ranking quality, termed resolution collapse~\cite{anon2026resolution}.
Others distinguish the effects of deterministic and redrawn errors~\cite{anon2026notall,song2026dithered} or certify planning budgets using target-task outcomes~\cite{li2026sufficientplan}.
RAP combines a threshold on predicted gain with a check for unrealized predicted progress.
Its threshold coefficient is calibrated with resets on source settings and transferred across encoder families.
Deployment requires neither target-task success labels nor target-task resets, and no additional scorer is trained.

\section{Settings and Protocol}
\label{supp:settings}

This section lists, for each setting of the main paper, the world model, the planner configuration, the default budget, the starts or episodes, the success criterion, and the way forward passes are counted (Table~\ref{tab:supp_settings}).
All settings use latent world models that predict, for an action sequence, the latent state it leads to and a cost, and a sampling-based planner that refines a pool of candidate action sequences over rounds.

\begin{table*}[t]
\centering
\caption{\textbf{Settings of the main paper.} Models, planner configurations, default budgets, starts, success criteria, and the counting of forward passes. Forward passes are relative to the default budget in every table of the paper.}
\label{tab:supp_settings}
\scriptsize
\setlength{\tabcolsep}{3pt}
\renewcommand{\arraystretch}{1.1}
\begin{tabular*}{\textwidth}{@{\extracolsep{\fill}}>{\raggedright\arraybackslash}p{0.10\textwidth}>{\raggedright\arraybackslash}p{0.15\textwidth}>{\raggedright\arraybackslash}p{0.21\textwidth}>{\raggedright\arraybackslash}p{0.19\textwidth}>{\raggedright\arraybackslash}p{0.13\textwidth}>{\raggedright\arraybackslash}p{0.14\textwidth}@{}}
\toprule
Setting & World model & Planner and default budget & Starts or episodes & Success criterion & Forward passes \\
\midrule
LeWM Cube, PushT, Reacher & LeWM~\cite{maes2026lewm}, end-to-end ViT-tiny~\cite{dosovitskiy2021vit,touvron2021deit} encoder, on OGBench Cube~\cite{park2025ogbench} and PushT~\cite{florence2021ibc,chi2023diffusionpolicy} and DM Control Reacher~\cite{tassa2018dmcontrol} & CEM~\cite{deboer2005tutorial} with 300 candidates and 30 elites, initial variance 1, horizon of 5 action blocks executed in full before replanning, 50-step budget, goal 25 steps ahead; default budget 30 rounds & 450 new starts per task, disjoint from the 430 development starts per task & The benchmark's own criterion; on Cube the cube ends within 4\,cm of the goal & 9{,}000 per decision at the default budget (300 candidates times 30 rounds) \\
DINO-WM PushT & DINO-WM~\cite{zhou2025dinowm}, official weights, DINOv2 backbone~\cite{oquab2024dinov2} & CEM with 300 candidates and 30 elites; default budget 30 rounds; each plan executes 25 steps within a 50-step budget & 3{,}000 single-plan records (1{,}000 starts drawn from the task's initial-state distribution times 3 seeds), each with its outcome at every allowed round count & The benchmark's own criterion & 9{,}000 per decision at the default budget \\
DINO-WM PointMaze~\cite{fu2020d4rl}, Wall & DINO-WM~\cite{zhou2025dinowm}, official weights, DINOv2 backbone & CEM of the released DINO-WM configuration; default budget 10 rounds & 500 starts per task, each a single-plan record with its outcome at every round count up to 10 & The benchmark's own criterion & Candidates times rounds per decision \\
JEPA-WM Meta-World & JEPA-WM~\cite{terver2026jepawms}, released Meta-World checkpoint, tasks Reach and Reach-Wall~\cite{yu2020metaworld} & The repository's CEM: 300 candidates, 10 elites, 6 model actions, 3 actions executed per decision; default budget 15 rounds; seven replans per episode & 400 test episodes, 200 per task. RAP's first 20 plans come from separate development episodes & The benchmark's own criterion, judged after the replans of the episode & 15 rounds of 300 candidates per decision at the default budget \\
NWM on RECON~\cite{shah2021recon} & NWM~\cite{bar2025nwm}, released XL checkpoint, sd-vae-ft-ema encoder~\cite{rombach2022ldm}, LPIPS~\cite{zhang2018lpips} (AlexNet~\cite{krizhevsky2012alexnet}) scoring & One CEM round: 120 candidates, 5 elites, 3 rollouts per candidate, 250 denoising steps for each of 8 future frames; the planner executes the mean of the 5 elites & 100 official queries from 36 recording sessions; 199 further queries from new sessions, one per session & Absolute trajectory error (ATE) and relative pose error (RPE) of 8 future waypoints, in the mean step length of the dataset (0.25\,m); lower is better & World-model rollouts per query: 360 at the default budget (120 candidates times 3 rollouts) \\
NWM on SCAND~\cite{karnan2022scand} & The same released NWM weights & The same planner & 20 official queries & ATE and RPE as above, in the mean step length of SCAND (0.38\,m) & Rollouts per query as above \\
\bottomrule
\end{tabular*}
\end{table*}

\subsection{Default budget}
\label{supp:defaultbudget}
Every LeWM row takes 30 CEM rounds as its default budget, the value of the released code: the evaluation configuration of the released repository sets 30 rounds for all four tasks, with 300 candidates, 30 elites, initial variance 1, a horizon of 5 action blocks executed in full before replanning, a 50-step budget, a goal 25 steps ahead, 50 evaluation episodes, and seed 42.
The LeWM paper~\cite{maes2026lewm} states the rounds twice: its Appendix~B gives 30, and its Appendix~D gives at most 30 on PushT and 10 on the other environments.
Three observations place 30 rounds behind the published planning success of that paper.
The released evaluation configuration uses 30 on every task; on the 50 Cube starts of the paper our default run at 30 rounds succeeds on 37 (74.0\%), against the published 74; and PushT, which both appendices put at 30 rounds, reproduces the published 96 once the elite standard deviation takes its sample form.
DINO-WM~\cite{zhou2025dinowm} PushT uses the 30 rounds of its default planner, DINO-WM PointMaze and Wall the 10 rounds of the released DINO-WM configuration, and JEPA-WM~\cite{terver2026jepawms} Meta-World~\cite{yu2020metaworld} the 15 rounds of its repository.
On PointMaze and Wall the estimate from the first 20 plans gives a stopping round above the budget. Therefore, RAP keeps the full 10 rounds (Table~\ref{tab:deep_estimate}).

\begin{table}[tp]
\centering
\caption{\textbf{On PointMaze and Wall the stopping round lies above the budget of 10 rounds. Hence, RAP keeps the full budget.} Noise unit $\hat\sigma$ (cost unit of the task), anchor round $k_{\mathrm a}$, decay rate $\gamma$, and the stopping round $k^\star$ of Algorithm~\ref{alg:rap} from the first 20 plans of each task, with the transferred constant of the DINOv2-based settings; step 6 caps $k^\star$ at the budget.}
\label{tab:deep_estimate}
\scriptsize
\setlength{\tabcolsep}{4pt}
\begin{tabular}{@{}l r r r r r@{}}
\toprule
Setting & $\hat\sigma$ & $k_{\mathrm a}$ & $\gamma$ & $k^\star$ before the cap & Executed \\
\midrule
DINO-WM PointMaze & 0.0163 & 2 & 2.17 & 16.1 & 10 \\
DINO-WM Wall & 0.0133 & 2 & 1.87 & 22.4 & 10 \\
\bottomrule
\end{tabular}
\end{table}

NWM runs one round of CEM in its released planner; the main paper counts its default budget in rollouts.

\subsection{Compute accounting and hardware}
\label{supp:compute}
Forward passes count the evaluations of the world model per decision: candidates times rounds for CEM and MPPI, and rollouts per query for NWM.
RAP's forward passes relative to the default budget are the stopping round over the default budget, taken per decision after the estimate; the 20 estimation decisions run at the default budget once per task and are counted separately as 20 plan executions, 0 resets, and 0 outcome labels.
Wall-clock times come from runs on the same GPU with the two round counts interleaved (Sec.~\ref{supp:closedloop}).
Runs use B200 and RTX PRO 6000 GPUs; times are medians of runs interleaved on the same card, and their ratios follow the ratios of forward passes.
LeWM and DINO-WM runs use the open-source library stable-worldmodel 0.1.1, installed from a fixed commit of its source tree; Reacher uses MuJoCo 3.11.0~\cite{todorov2012mujoco} for rendering.

\section{Effect of the Number of Rounds}
\label{supp:phenomenon}

This section backs Sec.~\ref{sec:phenomenon}.
It changes the score itself (Sec.~\ref{supp:truth}), gives the success against rounds on Meta-World reaching (Sec.~\ref{supp:metaworld}), and compares the planner's own cost with the real gain (Sec.~\ref{supp:stall}).
The quantities of RAP are collected in Table~\ref{tab:quantities_meaning}.

\subsection{Executing the plan of every round}
\label{supp:per_round}

\begin{figure*}[t]
\centering
\includegraphics[width=\textwidth]{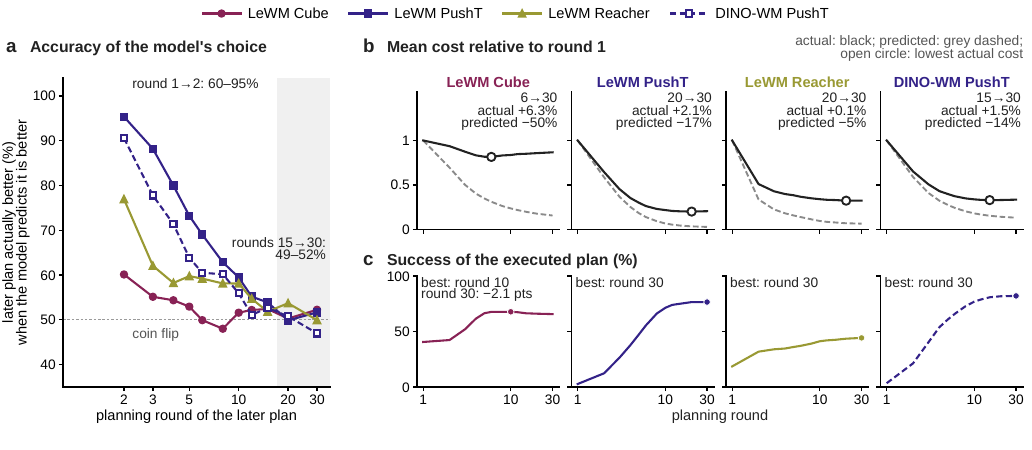}
\caption{\textbf{In four settings with two world models, the model's choice between two plans is mostly right at round~2 and about a coin flip after round~15, while the predicted cost keeps falling and the actual cost stops falling.} For every start, the planner runs CEM for 30 rounds, and the mean plan after each of rounds 1, 2, 3, 4, 5, 6, 8, 10, 12, 15, 20, and 30 is executed from the same start; each execution records the actual cost (the encoder distance between the reached and the goal image), the predicted cost of the same plan, and success. LeWM: 1{,}000 starts $\times$ 3 seeds per task, none of them among the test starts of Table~\ref{tab:rap_main}; DINO-WM PushT: the 3{,}000 records of Table~\ref{tab:rap_main}. (a)~Among comparisons of consecutive recorded rounds in which the model predicts the later plan to be better, the share in which the later plan is actually better: 60--95\% at round 1$\rightarrow$2 and 49--52\% over rounds 15$\rightarrow$20 and 20$\rightarrow$30 (shaded; dashed line: 50\%). 95\% bootstrap intervals over starts~\cite{efron1979bootstrap} lie within $\pm$2.5 points of these shares. (b)~Mean actual cost (black) and mean predicted cost (grey), each divided by its value at round~1; the open circle shows the round with the lowest mean actual cost, and the numbers give the change from that round to round~30. (c)~Success of the executed plan. On LeWM Cube the actual cost is lowest at round~6 and success is highest at round~10; both are worse at round~30 (+6.3\% and $-$2.1 points), the one setting of the four in which success falls with more rounds.}
\label{fig:cross_setting}
\end{figure*}

In all four settings in which we executed the plan of every round, the model's choice between consecutive plans is mostly right early in the search and about a coin flip after round~15 (Fig.~\ref{fig:cross_setting}).
Figs.~\ref{fig:case_early} and~\ref{fig:case_late} of the main text follow one PushT start; Fig.~\ref{fig:cross_setting} pools 3{,}000 first decisions per setting.
Over the 30 rounds the predicted cost keeps falling, while the actual cost stops falling between round~6 and round~20.
On LeWM Cube, the setting in which success falls with more rounds, the actual cost and the success of the executed plan are both worse at round~30 than at their best round.

\subsection{Scoring with the actual cost}
\label{supp:truth}\label{app:truth_dose}

The comparison noise $\sigma_{\mathrm c}$ below is the spread of the error that two plans from one state do not share.

\noindent\textbf{Weight of the actual cost in the score.}
On LeWM Cube each round simulates the 60 candidates that the model ranks best, of the 300, and selects the 30 elites among them by a score that mixes the standardized model cost with the standardized actual cost of the candidate.
The actual-cost weight $w$ is 0 (the actual cost is measured and the model alone ranks), 0.5, or 1 (the actual cost alone ranks); the checkpoint, the pool, the starts, the seeds, and the executor are the same at the three levels.
Each level runs 60 development starts, with 85, 76, and 75 executed decisions and a full 30-round record each.
Table~\ref{tab:truth_dose} gives the readings.
The real share of the last five rounds, the mean fall of the actual cost over the mean fall of the predicted cost, rises from $-0.07$ at $w=0$ through 0.18 at $w=0.5$ to 1.04 at $w=1$; the round of peak real gain moves from 2 to 3.
The mean signed error of the elite-mean plan (actual minus predicted latent cost, in latent-cost units; positive when the model is optimistic) falls with $w$ from 148.6 to 86.7 to 66.0 over the first six rounds and from 227.3 to 112.8 to 95.8 over the last five: the more of the actual cost enters the score, the less model optimism the planner can exploit.
The episode failure rate falls from 0.383 to 0.250 to 0.233, and the first round whose mean actual cost fall is non-positive moves from round 3 to 6 to 8, which means that the smaller the error, the later the planner starts to optimize it.
The progress share of RAP, read on the first 20 decisions with the planner's own mixed score as the predicted cost, rises from $-0.02$ at $w=0$ to 0.51 at $w=0.5$ and 1.00 at $w=1$; against the model's predicted cost alone it reads 0.33 and 0.24 at $w=0.5$ and 1.
On the 33 Cube starts that the default 30 rounds fail, 30 of them by opening the gripper with the cube in the air, the first decision scored with $w=1$ succeeds on all 33; the gripper opens during that decision on 5 of the 33 starts, four of which lift the cube again, against 30 of 33 under the model score.

\begin{table}[tp]
\centering
\caption{\textbf{Actual-cost weight $w$ of the score on LeWM Cube, 60 development starts per level.} Peak round of gain: round of the largest mean real gain; first round $\leq0$: first round whose mean actual cost fall over decisions is non-positive; late real share: mean fall of the actual cost over mean fall of the predicted cost of the elite-mean plan, last five rounds; signed optimism: mean of actual minus predicted latent cost of the elite-mean plan over the window, in latent-cost units; episode failure rate: failed episodes of the 60 (23, 15, and 14), closed loop.}
\label{tab:truth_dose}
\scriptsize
\setlength{\tabcolsep}{2.6pt}
\resizebox{\columnwidth}{!}{\begin{tabular}{@{}rrrrrrrr@{}}
\toprule
 & & Peak round & First round & Late real & \multicolumn{2}{c}{Signed optimism} & Episode \\
$w$ & Decisions & of gain & $\leq0$ & share & rounds 1--6 & last five & failure rate \\
\midrule
0 & 85 & 2 & 3 & $-0.07$ & 148.6 & 227.3 & 0.383 \\
0.5 & 76 & 3 & 6 & 0.18 & 86.7 & 112.8 & 0.250 \\
1 & 75 & 3 & 8 & 1.04 & 66.0 & 95.8 & 0.233 \\
\bottomrule
\end{tabular}}
\end{table}

\subsection{Meta-World reaching}
\label{supp:metaworld}

Table~\ref{tab:metaworld_rounds} gives the success of JEPA-WM's released Meta-World planner against its CEM rounds on the two reaching tasks of Sec.~\ref{sec:phenomenon}, 200 episodes per task.
Three rounds succeed on 52.3\% of the 400 episodes and the default 15 rounds on 38.5\%; both tasks reach their best success within five rounds and fall at the default budget.
RAP re-estimates its stopping round before every decision and succeeds on 47.0\% of the 400 episodes with 0.45 of the default forward passes.
On Reach it runs 6.4 rounds per decision on average and succeeds on 127 episodes against 96 of the default, rescuing 58 and losing 27 (exact two-sided test on these 85 episodes, $p=0.001$).
On Reach-Wall it runs 7.2 rounds and succeeds on 61 episodes against 58 with 0.48 of the forward passes.

\begin{table}[tp]
\centering
\caption{\textbf{On JEPA-WM's Meta-World reaching, three to five rounds succeed more often than the default 15.} Success (\%) of the released planner (300 candidates, 10 elites) at each round count, episodes in brackets; bold: best round count per row. RAP: the full rule in closed loop, which re-estimates its stopping round before every decision, with its forward passes relative to the default 15 rounds in brackets.}
\label{tab:metaworld_rounds}
\scriptsize
\setlength{\tabcolsep}{4pt}
\begin{tabular}{@{}l rrrrrr r@{}}
\toprule
CEM rounds & 1 & 3 & 5 & 8 & 10 & 15 (default) & RAP (comp.) \\
\midrule
Reach (200) & 5.5 & \textbf{62.0} & 58.0 & 50.5 & 60.5 & 48.0 & 63.5 (0.43) \\
Reach-Wall (200) & 1.0 & 42.5 & \textbf{45.5} & 32.5 & 38.0 & 29.0 & 30.5 (0.48) \\
Both tasks (400) & 3.3 & \textbf{52.3} & 51.8 & 41.5 & 49.3 & 38.5 & 47.0 (0.45) \\
\bottomrule
\end{tabular}
\end{table}

\subsection{RoboCasa kitchen scenes}
\label{supp:robocasa}

Table~\ref{tab:robocasa_rounds} gives the success of single executed plans against the planning rounds in the counter-top pick-and-place scenes of RoboCasa~\cite{nasiriany2024robocasa}, for reaching and placing with three world models: DINO-WM, JEPA-WM, and V-JEPA~2-AC~\cite{assran2025vjepa2}, each at the default of 15 rounds.
On DINO-WM's reaching and placing and on JEPA-WM's reaching, success is highest after the first round and falls by 8 to 12 points at the default budget, the same turn as on Cube and Meta-World.
JEPA-WM's placing stays level, and V-JEPA~2-AC's reaching rises from 12.5\% after one round to 37.5\% by round 8 and holds there at the default, the case of Sec.~\ref{sec:deep_pays} in which further rounds still pay.

\begin{table}[tp]
\centering
\caption{\textbf{In RoboCasa kitchen scenes, the reaching plans of DINO-WM and JEPA-WM succeed most often after one round and lose 10 to 12 points by the default 15.} Success (\%) of a single executed plan against the planning rounds on the counter-top pick-and-place scenes of RoboCasa; plans in brackets; bold: best round count per row. Each plan is executed once from its start and scored on the state it reaches.}
\label{tab:robocasa_rounds}
\scriptsize
\setlength{\tabcolsep}{3pt}
\begin{tabular}{@{}lrrrrrrr@{}}
\toprule
World model, task (plans) & 1 & 2 & 3 & 5 & 8 & 10 & 15 \\
\midrule
DINO-WM reaching (576) & \textbf{23.3} & 23.1 & 19.4 & 15.8 & 14.1 & 12.2 & 11.1 \\
DINO-WM placing (576) & \textbf{41.8} & 40.5 & 39.4 & 37.3 & 35.2 & 34.5 & 33.7 \\
JEPA-WM reaching (192) & \textbf{18.8} & 16.1 & 15.6 & 13.0 & 12.5 & 9.9 & 8.3 \\
JEPA-WM placing (192) & 43.2 & 42.7 & 43.2 & 41.7 & 43.2 & 42.7 & \textbf{43.8} \\
V-JEPA~2-AC reaching (96) & 12.5 & 28.1 & 32.3 & 34.4 & \textbf{37.5} & \textbf{37.5} & \textbf{37.5} \\
V-JEPA~2-AC placing (96) & 39.6 & 37.5 & 36.5 & 39.6 & 40.6 & 39.6 & \textbf{41.7} \\
\bottomrule
\end{tabular}
\end{table}

\subsection{Stopping on convergence}
\label{supp:stall}

A concurrent study stops CEM when the exponentially smoothed elite cost stalls (relative fall below $10^{-2}$ for two consecutive rounds, at least 3 rounds) on LeWM, DINO-WM, and TD-MPC2~\cite{hansen2024tdmpc2}.
It reports that the rule saves rounds where success plateaus with the round count and keeps optimizing where further rounds exploit model error, because the predicted cost keeps falling after success peaks~\cite{zhang2026knowing}.
The rule reads the planner's own cost trajectory.
RAP's estimate reads the plan's error, which compares the model's prediction with the latent cost observed after execution and therefore shows the exploitation of the model's error.
On our per-round records the cost-stall rule, implemented from the study's description, stops at 26 rounds on average (25.6) on LeWM Cube, where the closed-loop success on the 450 starts of the fifth test block is flat from 5 to 30 rounds (70.2 against 70.7\%), and on 32\% to 60\% of the adjacent-round steps of the 13 settings the predicted cost still falls while the real gain is negative (Table~\ref{tab:cost_stall}).
In closed loop on the 450 starts per task of main Table~\ref{tab:rap_main}, with its threshold chosen per task from $10^{-2}$, $3\times10^{-2}$, and $10^{-1}$ on 50 labeled development starts (the cheapest within two points of the default; $10^{-1}$, $3\times10^{-2}$, and $10^{-1}$ on Cube, PushT, and Reacher), the rule solves 320 Cube starts against the default's 323 (12 rescued, 15 lost) at 0.45 of the planning forward passes, where RAP solves 332 at 0.27; on PushT it solves 399 against 392 at 0.82 and on Reacher 377 against 385 at 0.34, and each decision adds two auxiliary predictions that these ratios leave out.

\begin{table*}[tp]
\centering
\caption{\textbf{A rule that reads only the elite cost keeps optimizing after the real gain has turned negative.} Cost-stall round: mean stopping round of the concurrent rule (exponentially smoothed elite cost, relative fall below the study's $10^{-2}$ for two consecutive rounds, at least 3 rounds, smoothing 0.5 where the study gives none) on each setting's per-round records; last column: share of adjacent-round steps on which the predicted cost still falls while the real gain is negative. Thresholds of $3\times10^{-2}$ and $10^{-1}$ move the stopping round on LeWM Cube to 21.2 and 12.1 rounds. Single-plan record: each start executes one plan, scored on the state it reaches. RoboCasa rows: reaching and placing in the kitchen scenes of RoboCasa~\cite{nasiriany2024robocasa}; V-JEPA~2-AC is the action-conditioned world model of V-JEPA~2~\cite{assran2025vjepa2}. A dash marks a setting that was not measured.}
\label{tab:cost_stall}
\scriptsize
\setlength{\tabcolsep}{3pt}
\begin{tabular}{@{}llrr@{}}
\toprule
Setting & Record & Cost-stall round & Cost falls, gain negative \\
\midrule
LeWM Cube & closed loop & 25.6 & 47\% \\
DINO-WM Cube & single-plan record & 24.8 & 45\% \\
LeWM PushT & closed loop & 26.8 & 32\% \\
DINO-WM PushT & single-plan record & 27.4 & 38\% \\
LeWM Reacher & closed loop & 15.6 & 41\% \\
JEPA-WM Meta-World Reach & closed loop & 10.9 & 47\% \\
JEPA-WM Meta-World Reach-Wall & closed loop & 11.2 & 47\% \\
RoboCasa DINO-WM reach & single-plan record & 6.7 & 60\% \\
RoboCasa DINO-WM place & single-plan record & 6.7 & 52\% \\
RoboCasa JEPA-WM reach & single-plan record & 7.7 & 52\% \\
RoboCasa JEPA-WM place & single-plan record & 7.0 & 43\% \\
RoboCasa V-JEPA~2-AC reach & single-plan record & 3.6 & 48\% \\
RoboCasa V-JEPA~2-AC place & single-plan record & 4.0 & 47\% \\
DINO-WM Wall & the study's released 30-round record & -- & 38\% \\
\bottomrule
\end{tabular}
\end{table*}

\section{Analysis of Each Kind of Error}
\label{supp:law}

This section develops the error models underlying Section~\ref{sec:law_structure}.
Section~\ref{supp:onset_proof} proves Proposition~\ref{prop:onset} for a general persistent-error drift and gives its closed form when the drift is a power of the gain.
Proposition~\ref{prop:supp_redrawn} treats one elite selection under independent Gaussian redrawn noise.
The section also derives the exponents (Sec.~\ref{supp:components}) and the redrawn drift (Sec.~\ref{supp:resampled}), and reports the injections on LeWM Cube (Sec.~\ref{supp:dose}) and DINO-WM PushT (Sec.~\ref{supp:dinowm}).

\noindent\textbf{Notation.}
The supplement uses the notation of the main paper: $\hat r_k$ is the predicted gain of round $k$, $r_k$ its actual gain, and $\delta_k=\hat r_k-r_k$ the increase of the plan's error (Eq.~\eqref{eq:gain_error_identity}).
The resolution $\hat r^\star$ is the predicted gain at which the conditional expected actual gain is zero, the threshold of Proposition~\ref{prop:onset}; RAP estimates it by $c\,\hat\sigma$ (Eq.~\eqref{eq:resolution_estimate}).
Two symbols are added: the realized share $y_k=r_k/\hat r_k$ of round $k$ (Eq.~\eqref{eq:share}) and the predicted gain in units of the resolution, $u=\hat r/\hat r^\star$.
Proposition~\ref{prop:onset} covers the persistent error; a shared error cancels in every comparison of plans, and Proposition~\ref{prop:supp_redrawn} covers one elite selection under redrawn noise.
The first implication of Proposition~\ref{prop:onset} (Sec.~\ref{sec:law_structure}) is the effect of $\rho$: a lower $\rho$ raises the threshold. Consequently, a default budget runs more rounds below it.
The second implication is the effect of $\lambda$: a larger persistent error raises the threshold, tested with injected persistent errors (Tables~\ref{tab:dose_redrawn} and~\ref{tab:dinowm_dose}).
The proposition concerns the expected visual goal cost; the rank correlation between the progress share $\hat\rho$, a proxy for $\rho$, and the success that the default budget loses tests the predicted direction on success (Sec.~\ref{supp:sign_test}).

\subsection{Proof of the main stopping criterion}
\label{supp:onset_proof}

\noindent\textbf{Proposition~\ref{prop:onset}} (Onset of harmful search, full statement)\textbf{.}
{\itshape Let $I\subset(0,\infty)$ be an interval of predicted gains. Assume that in every round $k$ the expected error increase at predicted gain $q$ is
\[
    \bar\delta(q)=\mathbb E[\delta_k\mid\hat r_k=q]=(1-\rho)q+\lambda g(q),\qquad q\in I,
\]
with $\rho\in(0,1]$, $\lambda>0$, and $g:I\to(0,\infty)$ independent of $k$, that $h(q)=g(q)/q$ strictly decreases on $I$, and that $h(\hat r^\star)=\rho/\lambda$ for some $\hat r^\star\in I$. Then the expected actual gain $\bar r(q)=\mathbb E[r_k\mid\hat r_k=q]$ is positive for $q>\hat r^\star$, zero at $q=\hat r^\star$, and negative for $q<\hat r^\star$, $q\in I$.}
With $I=(0,\infty)$ this is Proposition~\ref{prop:onset} of the main paper.

\noindent\emph{Proof.}
\noindent\emph{Step 1: expected actual gain.} The gain--error identity $r_k=\hat r_k-\delta_k$ (Eq.~\eqref{eq:gain_error_identity}) holds for every round. Taking the conditional expectation given $\hat r_k=q$, and using that $\hat r_k$ is fixed by this condition,
\begin{align*}
    \bar r(q)&=q-\bar\delta(q)=q-(1-\rho)q-\lambda g(q)\\
    &=\rho q-\lambda g(q)=q\,[\rho-\lambda h(q)].
\end{align*}
\noindent\emph{Step 2: sign.} Since $q>0$ and $\lambda>0$, $\bar r(q)$ has the sign of $\rho/\lambda-h(q)$.
\noindent\emph{Step 3: comparison with the threshold.} By assumption $h(\hat r^\star)=\rho/\lambda$. For $q>\hat r^\star$, strict decrease of $h$ gives $h(q)<h(\hat r^\star)=\rho/\lambda$, and hence $\bar r(q)>0$. For $q<\hat r^\star$, it gives $h(q)>\rho/\lambda$, and hence $\bar r(q)<0$. At $q=\hat r^\star$, $\bar r(q)=0$. Strict decrease also makes $\hat r^\star$ the only zero of $\bar r$ on $I$. \hfill$\square$

Two consequences follow, and both are used in the main paper.
\noindent\emph{(a) Stopping round.} Along a decreasing sequence of predicted gains in $I$, the rounds with $\hat r_k>\hat r^\star$ come first. Hence, by Step~3 the first round with $\hat r_k\le\hat r^\star$ is the first round with $\bar r(\hat r_k)\le0$.
\noindent\emph{(b) The two predictions.} Let $\hat r^\star_a$ and $\hat r^\star_b$ be the thresholds for two choices of the parameters with $\rho_b/\lambda_b<\rho_a/\lambda_a$, which is the case when $\rho$ is lowered or $\lambda$ raised with $g$ fixed. Then $h(\hat r^\star_b)=\rho_b/\lambda_b<\rho_a/\lambda_a=h(\hat r^\star_a)$, and since $h$ strictly decreases, $\hat r^\star_b>\hat r^\star_a$: the threshold rises, and a decreasing sequence of gains reaches it no later.

\noindent\textbf{Power-law case.}
For $g(q)=q^{p}$ with $p<1$, $h(q)=q^{p-1}$ is strictly decreasing, and dividing $\bar r(q)=\rho q-\lambda q^{p}$ by $q$ gives the expected share and the threshold in closed form,
\begin{gather}
    \frac{\bar r(q)}{q}=\rho\Big[1-\Big(\frac{\hat r^\star}{q}\Big)^{1-p}\Big],\label{eq:supp_mixture}\\
    \hat r^\star=\Big(\frac{\lambda}{\rho}\Big)^{1/(1-p)}=\hat r^\star_1\,\rho^{-1/(1-p)},\nonumber
\end{gather}
where $\hat r^\star_1=\lambda^{1/(1-p)}$ is the threshold for $\rho=1$.
The term $(1-\rho)q$ is the drift of a curvature mismatch, which loses the same share of every gain, and $\lambda q^{p}$ is the drift of a first-order persistent error (Sec.~\ref{supp:components}).
If $\rho<1$, the local slope of $\log\bar\delta$ against $\log q$ is $[(1-\rho)q+p\lambda q^{p}]/[(1-\rho)q+\lambda q^{p}]$, which lies strictly between $p$ and 1 and rises toward 1 at large gains. A single-power fit to the two parts together reads an exponent between $p$ and 1.

For a positive predicted gain, the exact gain--error identity can also be expressed as the realized share
\begin{equation}
    \frac{r_k}{\hat r_k}=1-\frac{\delta_k}{\hat r_k}.
    \label{eq:share}
\end{equation}
The proposition determines the sign of the conditional expected share $\mathbb E[r_k/\hat r_k\mid\hat r_k=q]$.
Persistence alone does not imply that search is harmful; the drift assumptions and an attainable threshold are required.

\medskip
\noindent\textbf{Shared and redrawn errors.}
An offset common to both proposals cancels exactly in their cost difference.
This algebraic cancellation is distinct from common random numbers, which correlate evaluations to reduce comparison variance~\cite{glasserman1992some}.
Proposition~\ref{prop:supp_redrawn} separately derives the redrawn-noise result for one elite selection with Gaussian candidate costs and independent additive Gaussian scoring noise.
The expected actual gain from the pool to the selected elite is positive, with retained share $s^2/(s^2+\sigma_r^2)$.
This relation has the form of the breeder's equation~\cite{falconer1996introduction} and is consistent with analyses of evolution strategies under noisy fitness~\cite{beyer2000noisy,arnold2002performance}.
It is a result for the stated selection model, rather than a guarantee for every round of an arbitrary CEM search.

\medskip
\noindent\textbf{Relation to RAP's estimates.}
The parameter $\rho$ sets the linear component of expected actual gain, while $\lambda$ scales the component of error tied to changes in the plan.
The measured progress share $\hat\rho$ compares the executed plan with its starting state and serves as an empirical proxy; it is not the actual gain between alternative search proposals.
This distinction motivates testing the association between progress share and the loss from an excessive search budget rather than treating that association as a direct theorem about success.

When $\rho$ is near one, the threshold is primarily determined by the persistent error.
If the expected error drift is the same function of gain after both are normalized by $\hat\sigma$, solving $q=\bar\delta(q)$ yields the same ratio $\hat r^\star/\hat\sigma$ across settings.
RAP transfers an estimate of this coefficient from source encoder families and scales it by the error magnitude observed on the target task.
When little predicted progress is realized, the separate progress check limits the search budget even if predicted gains remain above the estimated resolution.

\subsection{The exponent of each kind of error}
\label{supp:components}\label{sec:components}

\noindent\textbf{Summary.} The kind of error fixes the form of the share. A redrawn error keeps the share $s^2/(s^2+\sigma_{\mathrm r}^2)$ of each selection's predicted gain, which is Eq.~\eqref{eq:supp_share} with $1-p=2$ on the range $\hat r>\hat r^\star$. Therefore, its share lies between 0 and 1 and never turns negative (Proposition~\ref{prop:supp_redrawn}). A persistent error that is first order in the plan's displacement gives $p_{\mathrm{per}}=(1+\gamma)/(2\gamma)$, between $1/2$ (geometric convergence) and 1, and turns gains below $\hat r^\star$ into losses. A curvature mismatch removes the same share of every gain ($p=1$); together with a first-order part it gives $y=\rho\,[1-(\hat r^\star/\hat r)^{1-p}]$, whose resolution rises as the large-gain share $\rho$ falls (Eq.~\eqref{eq:supp_mixture}). An exponent near 1 in a single-power fit therefore means that the lost share hardly depends on the gain. We therefore read the kind of error from injected errors and from contrasts against a control on the same starts, and the location of the resolution from the sign of the real gain (Sec.~\ref{supp:sign_test}). The exponent $p$ only shapes the curve, and the stopping round depends on $\hat r^\star$ alone.

\noindent\textbf{Real share.}\par
Assume that the proposals of CEM converge to a nondegenerate local minimizer $\mathbf a^\star$ of the learned score.
Near it the score is quadratic in the remaining displacement $\mathbf a^{(k)}-\mathbf a^\star$. Hence, the predicted gain of a round is second order in that displacement, while a smooth error changes at first order in the displacement a round moves.
A round therefore realizes the share
\begin{equation}
    y_k=1-\frac{\delta_k}{\hat r_k},\qquad \delta_k=\lambda\,\hat r_k^{\,p},
    \label{eq:supp_share}
\end{equation}
where $p<1$ is the exponent of the drift $\delta_k$, the growth of the plan's error from round $k-1$ to round $k$, and $\lambda>0$ its coefficient, the case $\rho=1$, $g(q)=q^{p}$ of Proposition~\ref{prop:onset}.
The share is zero at the resolution $\hat r^\star=\lambda^{1/(1-p)}$ and negative below it whenever the predicted gain can fall below $\hat r^\star$, as it does under a first-order persistent error; redrawn noise holds the predicted gain above $\hat r^\star$ (Proposition~\ref{prop:supp_redrawn}). The exponent $p$ sets how fast the share falls toward zero and leaves the zero crossing, and with it the stopping round, to $\hat r^\star$.

\noindent\textbf{Four parts of the plan's error.}
Collect the absolute error of the executed plan over 20 decisions and the allowed round counts in one matrix.
The part common to all round counts of a decision is the \emph{shared} error; it cancels in every comparison of plans and enters the law only through the noise unit $\hat\sigma$.
The part common to all decisions at one round count is the \emph{persistent} error that the round count shares across decisions (a bias of the encoder or the predictor).
What remains contains the \emph{redrawn} error, a new draw at every scoring (a noisy score, a sampled generator), together with the part of the persistent error that differs between the plans of different decisions.
The decomposition is computed on the absolute error $|e|$.
The fourth part, \emph{curvature mismatch}, is the share of the error that grows with the squared displacement of the plan.

\noindent\textbf{Exponent of each kind.}
For a persistent error that is first order in the plan's displacement, let the remaining displacement shrink as $k^{-\upsilon}$ with $\upsilon>0$.
The predicted gain, second order in it, decays as $\hat r_k\propto k^{-(2\upsilon+1)}$ and the drift, first order, as $\delta_k\propto k^{-(\upsilon+1)}$.
With $\gamma=2\upsilon+1>1$ the decay rate of the predicted gain,
\begin{equation}
    p_{\mathrm{per}}=\frac{\upsilon+1}{2\upsilon+1}=\frac{1+\gamma}{2\,\gamma}\in\Big(\tfrac12,1\Big).
    \label{eq:supp_pper}
\end{equation}
The drift is positive when the search approaches the learned minimizer from the side on which the error grows, the side that selection on the predicted cost favors; the share then crosses zero at $\hat r^\star$ and is negative below it.
A slowly decaying predicted gain (small $\gamma$) lets the error keep pace with the gain and pushes the exponent toward 1, and a fast decay brings it to $1/2$; geometric convergence is the limit $\gamma\to\infty$ with exponent $1/2$.
A curvature mismatch about the learned minimizer changes at the same order as the gain. This means that its exponent is 1 and its share is the ratio of the true to the learned curvature along the approach, a positive constant: in one dimension, with $z$ the displacement from the learned minimizer, $\widehat C=z^2$ and $C=\beta z^2$ give $\delta=(1-\beta)\,\hat r$ and $y=\beta$.
Decay rates of 1.78 to 3.06, measured on the per-round logs of the first 20 decisions, give $p_{\mathrm{per}}=0.78$ to $0.66$.
Measured directly, the decay rate of the drift over that of the gain has a median of 0.50 over the 47 settings and conditions, below the median 0.78 that the formula gives from each setting's decay rate (rank correlation 0.48). As a result, the formula approximates the exponent from above; it assumes that the remaining displacement shrinks as a power of the round.
Readings at or below $1/2$, such as this median, lie outside the range $(\tfrac12,1)$ that a first-order persistent error allows; they agree with a drift that also contains redrawn error, whose root-mean-square does not decay with the round and which enters the fit through the steps of positive drift.
Redrawn error, independent across rounds, has zero mean drift for the re-scored executed plan, the accounting of our fits; it widens the spread of the drift to $\sqrt2\,\sigma_{\mathrm r}$ per round (Sec.~\ref{supp:resampled}), and since the fit keeps the steps of positive drift, the exponent it reads falls as the noise grows, a property of the estimator.

\noindent\textbf{Two persistent parts.}
A curvature mismatch and a first-order persistent error together give the drift $\bar\delta(q)=(1-\rho)q+\lambda q^{p}$, the power-law case of Proposition~\ref{prop:onset}.
Its share and resolution have the closed form of Eq.~\eqref{eq:supp_mixture}, and a single-power fit to it reads an exponent between $p$ and 1 (Sec.~\ref{supp:onset_proof}).

Two readings follow.
A single-power exponent near 1 means that the curvature part dominates over the observed gains; the exponent then locates no resolution, and $\rho$ decides whether deeper search pays: a share $\rho$ well above zero keeps every round paying, and as $\rho\to0$ the resolution rises above the gains of all but the first rounds.
Under this model the cumulative share of a search, $\sum_k r_k/\sum_k \hat r_k=\rho\,[1-\sum_k \hat r_k(\hat r^\star/\hat r_k)^{1-p}/\sum_k \hat r_k]$, lies below $\rho$ and approaches $\rho$ when the large early gains carry most of the predicted progress.
The progress share $\hat\rho$ of RAP (Eq.~\eqref{eq:progress}) measures progress from the state observed before execution and takes a ratio of medians; it equals this cumulative share when the initial proposal's predicted and actual costs both equal the cost before execution and the medians are replaced by means, and it serves as an empirical proxy for $\rho$ otherwise.

\subsection{The drift under redrawn noise}
\label{supp:resampled}\label{app:resampled_noise}

The identity $y=1-\delta/\hat r$ holds for any drift; this subsection derives the drift for one source, noise redrawn at every scoring, and its constant.
In this subsection $n_{\mathrm c}$ and $n_{\mathrm e}$ denote the numbers of candidates and elites of one selection and $f_{\mathrm e}=n_{\mathrm e}/n_{\mathrm c}$ the elite fraction.

\noindent\emph{Accounting.}
The identity holds under three accountings that differ in the object carrying the predicted cost.
On the \emph{pool} accounting a round's predicted gain is the pool mean minus the elite mean and its real gain is the difference of the actual costs of the same candidates.
On the \emph{planner} accounting it is the difference of the elite means of adjacent rounds, the value that LeWM's planner returns.
On the \emph{re-scored} accounting the executed mean is scored again by the model and adjacent rounds are differenced; the law fits of the main text use this one.

\begin{proposition}[One elite selection under redrawn noise]
\label{prop:supp_redrawn}\label{cor:supp_redrawn}
Let the actual costs of $n_{\mathrm c}$ candidates be independent normal draws with standard deviation $s>0$, let each candidate be scored with independent normal noise of standard deviation $\sigma_{\mathrm r}>0$, and let the $n_{\mathrm e}<n_{\mathrm c}$ candidates with the lowest scores form the elite.
On the pool accounting the expected real gain of the selection is positive, and its share of the expected predicted gain is
\[
    y=\frac{s^2}{s^2+\sigma_{\mathrm r}^2}\in(0,1).
\]
\end{proposition}
\noindent\emph{Proof.}
\noindent\emph{Step 1: notation.} Write $C_j$ for the actual cost of candidate $j$, $\widehat C_j=C_j+\sigma_{\mathrm r}\xi_j$ for its score with $\xi_j$ standard normal, $v=\sqrt{s^2+\sigma_{\mathrm r}^2}$ for the standard deviation of a score, and $Z_j=(\widehat C_j-\mathbb E\widehat C_j)/v$ for the standardized score. Let $i_{\mathrm e}$ be the expected mean of the $n_{\mathrm e}$ largest of $n_{\mathrm c}$ independent standard normal draws; by the symmetry of the normal distribution, the mean of the $n_{\mathrm e}$ smallest has expectation $-i_{\mathrm e}$.
\noindent\emph{Step 2: regression on the score.} $C_j$ and $\xi_j$ are independent normal variables. Consequently, $(C_j,\xi_j,Z_j)$ is jointly normal, and the triples of different candidates are independent. With $\operatorname{Var}Z_j=1$, $\operatorname{Cov}(C_j,Z_j)=s^2/v$, and $\operatorname{Cov}(\xi_j,Z_j)=\sigma_{\mathrm r}/v=\omega$, the conditional means given all scores are
\begin{align*}
    \mathbb E[C_j\mid Z_1,\ldots,Z_{n_{\mathrm c}}]&=\mathbb E C_j+\frac{s^2}{v}Z_j,\\
    \mathbb E[\xi_j\mid Z_1,\ldots,Z_{n_{\mathrm c}}]&=\omega Z_j.
\end{align*}
\noindent\emph{Step 3: the elite.} The elite set is a function of the scores alone. Therefore, averaging Step~2 over the elite and taking expectations gives an expected elite mean of $\mathbb E C_j-(s^2/v)\,i_{\mathrm e}$ for the actual cost and $-\omega\,i_{\mathrm e}$ for the noise $\xi$, while the pool means of $Z$ and $\xi$ have expectation zero.
\noindent\emph{Step 4: the two gains.} The predicted gain is the pool mean of the scores minus their elite mean, $v$ times the corresponding difference of $Z$, with expectation $\hat r=v\,i_{\mathrm e}$. The real gain is the pool mean of the actual costs minus their elite mean, with expectation $r=(s^2/v)\,i_{\mathrm e}$, which is positive because $s>0$ and $i_{\mathrm e}>0$.
\noindent\emph{Step 5: the share.} Dividing, $y=r/\hat r=s^2/v^2=s^2/(s^2+\sigma_{\mathrm r}^2)$, which lies strictly between 0 and 1 because $s>0$ and $\sigma_{\mathrm r}>0$. \hfill$\square$

In the notation of Eq.~\eqref{eq:supp_share}, redrawn noise is the case $1-p=2$ with resolution $\hat r^\star=\hat r_{\mathrm f}$ on the range $\hat r>\hat r^\star$: the predicted gain stays above the resolution, the share tends to 0 only as the pool converges ($s\to0$), and it is never negative.
The share $y$ is the ratio $s^2/(s^2+\sigma_{\mathrm r}^2)$ of the breeder's equation of quantitative genetics~\cite{falconer1996introduction}, in its order-statistic form.
The noise-dominated constant $i_{\mathrm e}\sigma_{\mathrm r}$ rises with the selection intensity of the elite fraction ($i_{\mathrm e}=2.048$, $1.746$, $1.395$ at $f_{\mathrm e}=0.05$, $0.1$, $0.2$ and $n_{\mathrm c}=300$) and depends on the candidate count only through the finite-sample correction ($1.730$, $1.746$, $1.752$ at $n_{\mathrm c}=100$, $300$, $900$ and $f_{\mathrm e}=0.1$).
The difference of two independent scorings of one plan has standard deviation $\sqrt2\,\sigma_{\mathrm r}$. This means that the comparison noise $\sigma_{\mathrm c}\to\sqrt2\,\sigma_{\mathrm r}$ and $\delta/\sigma_{\mathrm c}\to i_{\mathrm e}/\sqrt2=1.235$ for 30 of 300 candidates.

\subsection{Injected error on LeWM Cube}
\label{supp:dose}\label{app:zero_label}

We inject one kind of error into the score of LeWM's Cube planner and hold the planner, the starts, and the seeds fixed.
The injected error is scaled to the noise unit $\hat\sigma$ of the setting, the exponent is fitted on the eight steps between adjacent allowed round counts (1, 2, 3, 5, 8, 10, 15, 20, 30 rounds), and every condition of this subsection runs the same 150 development starts as main Fig.~\ref{fig:law}a--c.

\noindent\textbf{Dose of redrawn noise.}
Table~\ref{tab:dose_redrawn} lists the readings of each condition.
The best round count moves from 5 without injected error to 8, 10, and 20 rounds at 0.25, 0.5, and 1 times $\hat\sigma$ of redrawn noise. As a result, deeper search keeps paying under redrawn noise.
Under the primary estimator the exponent reads 0.892 without injection and 0.719 to 0.724 under the three doses: redrawn error carries no mean drift and widens the spread of the drift, which lowers the exponent that the fit reads from the steps of positive drift.
The same truncation raises the fitted $\hat r^\star$ of the redrawn rows; redrawn noise adds no mean drift on the re-scored accounting (Sec.~\ref{supp:resampled}). Consequently, these values describe the fitted curve and do not locate a zero of the expected real gain, in line with the later best round count.
A shared error of one unit leaves the success curve, the exponent, and the resolution of the uninjected run unchanged, and a persistent smooth error of one unit raises the exponent to 0.967 and the resolution from 22.9 to 3{,}623 cost units.
On these 150 starts the late drop of the real gain reads 10.7 cost units without injected error, 6.8 under redrawn noise of one unit, and 34.8 under a persistent smooth error of one unit (main Fig.~\ref{fig:law}a--c).

\begin{table}[tp]
\centering
\caption{\textbf{Injected error on LeWM Cube, 150 development starts per condition: redrawn noise moves the best round count later, and a persistent error raises the exponent and the resolution.} $p$: the primary estimator, a log-linear fit over the eight steps between the nine allowed round counts on the steps of positive drift; $\hat r^\star$: the resolution in cost units; best rounds: the round count of the highest closed-loop success (\%, last column), ties to the smaller; plateau: the smallest round count within two points of the best success.}
\label{tab:dose_redrawn}\label{tab:dose_components}
\scriptsize
\setlength{\tabcolsep}{3pt}
\begin{tabular}{@{}l r r r r r@{}}
\toprule
Injected ($\times\hat\sigma$) & $p$ & $\hat r^\star$ & Best rounds & Plateau & Best succ. \\
\midrule
None & 0.892 & 22.9 & 5 & 5 & 74.0 \\
Redrawn, 0.25 & 0.719 & 61.7 & 8 & 5 & 72.0 \\
Redrawn, 0.5 & 0.720 & 65.1 & 10 & 8 & 71.3 \\
Redrawn, 1 & 0.724 & 60.0 & 20 & 10 & 68.0 \\
Shared, 1 & 0.892 & 22.9 & 5 & 5 & 74.0 \\
Persistent smooth, 1 & 0.967 & 3{,}623 & 5 & 3 & 64.0 \\
\bottomrule
\end{tabular}
\end{table}

\subsection{Injected error on DINO-WM PushT}
\label{supp:dinowm}\label{app:dinowm_dose}

\noindent\emph{Design.}
The injections of Sec.~\ref{supp:dose} are repeated on the DINO-WM PushT planner (the official weights converted layer by layer, DINOv2 backbone) on the first 30 development starts.
CEM runs 300 candidates and 30 elites, the allowed round counts are 1, 2, 3, 5, 8, 10, 15, 20, and 30, each plan executes 25 steps within a 50-step budget, and the injected error is scaled by the noise unit $\hat\sigma=1.7528$ at 0.25, 0.5, and 1 times.
A shared error shifts every candidate of a decision by the same amount, a redrawn error is drawn anew at every evaluation, and a persistent error is either a smooth field fixed across rounds (a linear term plus eight sinusoids of the action sequence) or a fixed quadratic form $\tfrac12\mathbf a^\top M\mathbf a$ of the action sequence with a random symmetric $M$, rescaled at every scoring to unit spread over the candidates; the quadratic form is centred at zero action. Therefore, at the learned minimizer it carries a first-order part as well as a change of curvature (Eq.~\eqref{eq:supp_mixture}).
All 13 conditions (no injection and the four kinds at three doses) use the same starts, episode numbers, and time steps.

\noindent\emph{Readings.}
Persistent error lifts the fitted exponent with the dose, to 0.92 for the smooth field and 1.00 for the fixed quadratic error at full dose (Table~\ref{tab:dinowm_dose}), and deepens the late drop from 0.022 without injection to between 0.26 and 1.12; the difference from no injection is positive in all 4{,}000 resamples of the 30 starts for each of the six persistent conditions.
Shared error gives the exponent, the late drop, and the best round count of no injection digit for digit; the largest per-start, per-round-count difference in cost is 0.0, $1.5\times10^{-8}$, and 0.0 at the three doses.
Redrawn error moves the best closed-loop round count from 15 rounds (28 of 30 successes) to the largest allowed count, 30, at every dose (26, 22, and 18 of 30 successes), and the mean real gain keeps rising to round 30 (0.809, 0.915, and 0.957 against 0.623 without injection).
The exponent is the log-log slope of the error growth against the predicted gain over the decisions in which both are positive; the late drop is the peak of the mean real gain minus its value at round 30, in cost units; the best round count is the one with the most successes, ties to the smallest.

\begin{table}[tp]
\centering
\caption{\textbf{On DINO-WM PushT the three kinds of error move the readings in the direction that main Sec.~\ref{sec:law_structure} states.} 30 development starts; doses are multiples of the noise unit. Exponent: the number of decisions that enter the fit is in parentheses; without injection and under shared error only 5 decisions have a positive drift, too few for a fit. Best rounds: successes of 30 in parentheses. Shared error equals no injection in every reading at all three doses. A dash is a reading that main Sec.~\ref{sec:law_structure} does not use for that kind of error.}
\label{tab:dinowm_dose}
\scriptsize
\setlength{\tabcolsep}{2.6pt}
\begin{tabular}{@{}lrrr@{}}
\toprule
Condition (dose) & Exponent (points) & Late drop & Best rounds (of 30) \\
\midrule
No injection & -- & 0.022 & 15 (28) \\
Shared error, 0.25, 0.5, 1 & -- & 0.022 & 15 (28) \\
\midrule
Persistent smooth, 0.25 & 0.53 (50) & 0.289 & -- \\
Persistent smooth, 0.5 & 0.79 (56) & 0.259 & -- \\
Persistent smooth, 1 & 0.92 (55) & 0.287 & -- \\
Persistent, fixed quadratic, 0.25 & 0.96 (58) & 0.499 & -- \\
Persistent, fixed quadratic, 0.5 & 0.98 (57) & 0.734 & -- \\
Persistent, fixed quadratic, 1 & 1.00 (59) & 1.117 & -- \\
\midrule
Redrawn error, 0.25 & -- & -- & 30 (26) \\
Redrawn error, 0.5 & -- & -- & 30 (22) \\
Redrawn error, 1 & -- & -- & 30 (18) \\
\bottomrule
\end{tabular}
\end{table}

\subsection{Locating the resolution by the sign of the real gain}
\label{supp:sign_test}

The resolution is the predicted gain at which the expected real gain is zero. As a result, its location can be tested without the exponent.
The resolution is transferred from settings with other image encoders and fixed before the held-out setting is read; a step whose predicted gain lies below it should then lose actual cost.
On the pool accounting under a redrawn error, and under a lost share that lies between 0 and 1 and does not depend on the gain, the expected real gain is positive at every predicted gain; on the re-scored accounting the same holds wherever the expected predicted gain is positive, since redrawn noise adds no mean drift there.
When the noise of the real gain is also symmetric, the real gain is then negative at most as often as positive. Consequently, the best rule there is that every gain is real, and a threshold at $\hat r^\star>0$ can beat it only where the real gain turns negative below $\hat r^\star$.
On the 44 steps of the four main-table settings, the transferred resolution gives the sign of the real gain on 42, the rule that every gain is real on 34, and each setting's majority sign on 35.
On the 8 steps where the first two rules disagree, the resolution is right on all 8 (one-sided exact sign test, $p=0.0039$), and none of 10{,}000 permutations of the real gains within each setting reaches 42.
The median real share is $-0.47$ [$-0.74$, $-0.05$] below the resolution and 0.76 [0.45, 0.83] above it (intervals from 2{,}000 resamples of whole settings).
Over all 13 settings with per-round records, 167 steps, the resolution gives the sign on 117 and the rule that every gain is real on 93; on the 62 steps where they disagree the resolution is right on 43 ($p=0.0016$), the permutation $p$ is 0.003, and the median real share is $-0.73$ [$-1.18$, $-0.05$] below the resolution and 0.46 [0.08, 0.74] above it.
Each setting's majority sign, which reads the real signs themselves, gives 125 of the 167; we list it as a descriptive reference.
The test has power where the allowed round counts cross the resolution, as on the two Cube settings and Meta-World reaching, and where every step lies above it, the stopping round rests on Proposition~\ref{prop:onset} alone.

\noindent\textbf{The resolution and the progress check.}
Grouping the 13 settings by the progress share of their first 20 plans at $\tau=0.1$ separates the two cases of Eq.~\eqref{eq:supp_mixture}, $\rho$ well above zero and $\rho$ near zero.
On the settings with $\hat\rho\ge\tau$, the steps above the resolution keep a median real share of 0.66 [0.30, 0.82], and those below it $-0.40$ [$-1.43$, 0.66].
On the settings with $\hat\rho<\tau$, LeWM Cube, the three RoboCasa reaching settings, and RoboCasa placing with DINO-WM, the real share is already negative at the step from round 6, median $-1.68$ [$-5.81$, $-0.47$] across settings; these are the settings on which RAP stops after its short search.
RoboCasa placing with DINO-WM lacks one post-execution observation among its first 20 plans. Therefore, its share lies between 0.07 and 0.21; placing it in the high group instead gives 0.58 [0.21, 0.82] above the resolution and $-1.96$ [$-5.81$, $-0.47$] at round 6.
On Meta-World and RoboCasa RAP reads the share at every decision, and the grouping by the first 20 plans approximates it.

\noindent\textbf{Progress share and the loss of the default budget.}
On 20 settings and conditions with closed-loop success at several fixed round counts (the three LeWM settings of Table~\ref{tab:rap_main}, DINO-WM PushT without and with the four persistent injections of Sec.~\ref{supp:dinowm}, three appearance changes of LeWM PushT, and nine conditions of LeWM Cube: no injection, a shared error, redrawn noise, and two kinds of persistent error at three doses each), the progress share of the first 20 plans ranks against the loss of the default budget, the best fixed round count read up to that point minus the default success, with Spearman $-0.716$ with the progress shares of the current rule; resampling the four base tasks with all their conditions gives [$-0.904$, $-0.200$].
The best fixed round count is chosen on the test outcomes. Hence, this loss is an upper reference for what any stopping rule can recover.

\section{Resolution-Aware Planning in Detail}
\label{supp:rap}

This section backs Sec.~\ref{sec:reading}.
It gives the algorithm (Sec.~\ref{supp:alg}), the transferred resolution and its held-out test (Sec.~\ref{supp:transfer}), the sensitivity of the stopping round to its constant and to the number of decisions (Sec.~\ref{supp:sensitivity}), and the comparison with rules that use outcome labels or resets (Sec.~\ref{supp:zerolabel}).

\subsection{Algorithm}
\label{supp:alg}

Table~\ref{tab:quantities_meaning} lists what each quantity of RAP measures, how RAP obtains it, and what a high or a low value means.
\begin{table}[t]
\centering
\caption{\textbf{Quantities of RAP, with the meaning of each, how RAP obtains it, and how to read its value.} All four come from $N$ executed plans of the new task, with no labels, resets, or training; only $c$ is measured once, with resets, on other image encoders. By Proposition~\ref{prop:onset}, a round whose predicted gain exceeds the exact resolution lowers the actual cost in expectation; RAP estimates the resolution by $c\,\hat\sigma$.}
\label{tab:quantities_meaning}
\footnotesize
\setlength{\tabcolsep}{2.5pt}
\renewcommand{\arraystretch}{1.0}
\begin{tabular}{@{}>{\raggedright\arraybackslash}p{0.125\columnwidth}>{\raggedright\arraybackslash}p{0.44\columnwidth}>{\raggedright\arraybackslash}p{0.38\columnwidth}@{}}
\toprule
Quantity & What it measures; how RAP obtains it & High value; low value \\
\midrule
$\hat\sigma$, noise unit & How far the predicted cost of an executed plan is off; median $|e|$ over the $N$ plans & High: the model is imprecise on the task; low: precise \\
$\hat r^\star=c\,\hat\sigma$, resolution & Smallest gain per round that still lowers the actual cost; $c$ measured with resets on other image encoders and transferred & High: rounds stop helping early; low: deeper search keeps helping \\
$\hat\rho$, progress share & Fraction of the predicted progress that the robot makes; ratio of medians, Eq.~\eqref{eq:progress} & Near one: the progress is real; below $\tau$: the search follows the error. Hence, RAP runs a short search \\
$k^\star$, stopping round & Round at which the gain reaches $\hat r^\star$; power law fitted to the decay of the gain, Eq.~\eqref{eq:depth} & High: more rounds, at most $K$; low: an early stop that saves compute \\
\bottomrule
\end{tabular}
\end{table}

Algorithm~\ref{alg:rap} gives the full procedure.
RAP takes a world-model planner, its default budget of $K$ rounds, and the round counts that the planner allows.
It returns one stopping round per task and runs the closed loop at that round.
The estimate comes from the first 20 decisions of a new task, which the planner runs at the default budget anyway: it costs 20 plan executions, no reset, and no outcome label of the target task. In the LeWM settings, these are the first decisions of 20 training starts outside the test starts.

\begin{algorithm}[t]
\caption{RAP in full: one stopping round per task from 20 executed plans}
\label{alg:rap}
\footnotesize
\textbf{Input:} planner with the default budget of $K$ rounds and its allowed round counts; the transferred resolution ratio $\hat r^\star/\hat\sigma$ (0.018 for the LeWM tasks, 0.011 for the DINOv2-based models).
\begin{enumerate}[leftmargin=*,nosep,label=\arabic*.]
\item \textbf{Run.} Plan and execute the first 20 decisions at $K$ rounds. In every round $k$ record the predicted gain $\hat r_k$, the fall of the model's predicted cost of the planner's plan, the mean of the refitted Gaussian; for every executed plan record its error, the actual cost minus the predicted cost.
\item \textbf{Noise unit.} $\hat\sigma\leftarrow$ median absolute error of the 20 executed plans.
\item \textbf{Anchor round.} For each of the 20 decisions find the first round with $\hat r_k<\hat\sigma$; $k_{\mathrm a}\leftarrow$ the median of these rounds. If at least 10 of the 20 decisions already have $\hat r_1<\hat\sigma$, the estimate is censored: the first crossing is not observed.
\item \textbf{Decay.} $\overline{\hat r}_k\leftarrow$ mean predicted gain over the 20 decisions; $\gamma\leftarrow$ minus the slope of $\log\overline{\hat r}_k$ against $\log k$, fitted over the rounds $k\ge3$ with a positive mean.
\item \textbf{Stopping round.} $k^\star\leftarrow k_{\mathrm a}\,(\hat\sigma/\hat r^\star)^{1/\gamma}$, the round at which the decaying gain $\hat r_k=\hat\sigma\,(k/k_{\mathrm a})^{-\gamma}$ reaches the resolution $\hat r^\star$.
\item \textbf{Cap.} If the estimate is censored, if $k^\star\ge K$, or if the gain does not decay ($\gamma\le0$), set $k^\star\leftarrow K$: RAP then keeps the default budget, and the progress check decides whether to cut it.
\item \textbf{Progress check.} $\hat\rho\leftarrow$ median actual progress over median predicted progress of the 20 executed plans (Eq.~\eqref{eq:progress} of the main paper); if $\hat\rho<0.1$, set $k^\star\leftarrow\min(k^\star,k_{\mathrm s})$ with $k_{\mathrm s}=8$, a short search whose gains are the most likely to be real (the ablation uses the earlier $k_{\mathrm s}=5$).
\item \textbf{Deploy.} Let $k_{\mathrm{lo}}\le k^\star\le k_{\mathrm{hi}}$ be the two allowed round counts around $k^\star$. At each later decision run $k_{\mathrm{hi}}$ rounds with probability $(k^\star-k_{\mathrm{lo}})/(k_{\mathrm{hi}}-k_{\mathrm{lo}})$ and $k_{\mathrm{lo}}$ rounds otherwise, and execute the best plan after the last round.
\end{enumerate}
\end{algorithm}

\noindent\textbf{Notes on the algorithm.}
\begin{itemize}[leftmargin=*,nosep]
\item \emph{Start of the fit.} The first two rounds of CEM are its start-up, where the sampling distribution is still wide and the gain sits below the power law that the later rounds follow. The fit therefore starts at round 3, and the stopping round extrapolates the power law past the anchor round.
\item \emph{Source of each quantity.} $\hat\sigma$, $k_{\mathrm a}$, and $\gamma$ come from the same 20 plans. The resolution enters in units of the noise unit and is transferred from the other settings (Sec.~\ref{supp:transfer}), which means that the target task contributes no measurement to it.
\item \emph{Approximations.} Equation~\eqref{eq:depth} applies the threshold of Proposition~\ref{prop:onset}, which concerns the predicted gain of one decision, to the fitted mean predicted gain of the 20 decisions, and anchors the fit at the median first round below $\hat\sigma$. Both steps are plug-in approximations. For $g(q)=q^{p}$ with $0<p<1$, the expected real gain $\rho q-\lambda q^{p}$ is convex in $q$, and by Jensen's inequality the mean-gain round therefore comes no later than the round at which the decision-averaged expected real gain turns nonpositive.
\item \emph{Fractional rounds and MPPI.} A stopping round between two allowed round counts is realized by the mixture of step 8, whose mean number of rounds equals the stopping round. The same procedure applies to the iterations of MPPI (Sec.~\ref{supp:mppi}).
\end{itemize}

\noindent\textbf{Per-decision reading.}
The per-decision reading takes the noise unit and the progress share from the last executed plan, and it reads the predicted gain of each round on the part of the plan that the robot executes.
When the progress share is below 0.1, the search runs the short search and does not read the gain; otherwise it stops after the first round whose predicted gain falls below the transferred resolution $\hat r^\star=c\,\hat\sigma$. The budget caps every search. When the last plan's predicted progress is zero, the progress share keeps the value of the first 20 plans.
The progress shares of the first 20 plans lie below 0.06 or above 0.13 in every setting. As a result, any $\tau$ between gives the same decisions.
The short search of eight rounds was chosen on development starts of the injected errors of main Sec.~\ref{sec:law_evidence} without any Cube result, and the earlier five rounds, set on Cube, remain in the readings on the 430 development starts.
The configuration of the main table uses the settings of every other task: the transferred constant ($c=0.011$ for the DINOv2-based settings), $\tau=0.1$, a short search of eight rounds, and the default budget as the cap per decision. A reference configuration on Meta-World Reach caps each decision at five rounds and uses a one-round short search, both chosen by success on development episodes, which share no episode with the test episodes; it shows what a few development labels add.

\noindent\textbf{Injected persistent error.}
The progress check detects a strong persistent error out of sample in three of the four added-error conditions (Table~\ref{tab:persistent}; main Sec.~\ref{sec:law_evidence}).
On DINO-WM PushT, a persistent error added to the predicted cost cuts the default's success by more than half.
Under all four errors the stopping round lies beyond the budget or does not exist.
Without the progress check, the cap of step~6 then keeps RAP at the default budget.
Under the stronger smooth field and under both strengths of the quadratic error, the progress share lies below $\tau=0.1$.
RAP then stops after its eight-round short search and recovers 13 to 34 points with 0.27 of the default forward passes.

\begin{table}[tp]
\centering
\footnotesize
\setlength{\tabcolsep}{2.8pt}
\renewcommand{\arraystretch}{1.13}
\newcommand{\bst}[1]{\textbf{#1}}
\caption{\textbf{Under three of the four persistent errors on DINO-WM PushT and all six on LeWM Cube, the progress share falls below $\tau=0.1$, and RAP's eight-round short search beats the default by 13 to 34 points on PushT and by 5 to 15 points on Cube.} A smooth field or a fixed quadratic error centred at zero action (0.25, 0.5, or 1 noise unit) is added to the predicted cost. DINO-WM PushT: 100 new starts per error and 200 for the quadratic $\times$0.5 error ($^\dagger$, half budget not run); without added error the default succeeds on 87 of the first 100 starts. LeWM Cube: 150 starts per error. On Cube, RAP runs the short search at every decision. As a result, its column repeats the fixed-eight run on the same starts and seeds. Success (\%); bold: best in the row. The half-budget and fixed-round columns run 15, 5, and 8 of the default 30 rounds, which use 0.50, 0.17, and 0.27 of the default forward passes. RAP comp.: RAP's forward passes relative to the default; $\hat\rho$: progress share of 20 plans on separate development starts. Fixed five rounds do better on Cube under five of the six errors, and lose up to 21 points on the settings of Table~\ref{tab:rap_main}. --: not run.}
\label{tab:persistent}
\begin{tabular}{@{}l cccc >{\columncolor{rapbg}}c cc@{}}
\toprule
 & Default & Half & Fixed & Fixed & & RAP & \\
Added error & (30) & (15) & 5 & 8 & \textbf{RAP} & comp. & $\hat\rho$ \\
\midrule
\multicolumn{8}{@{}l}{\textit{DINO-WM PushT}} \\
Smooth $\times$0.25 & 33 & 50 & 54 & \bst{58} & 37 & 1.00 & 0.13 \\
Smooth $\times$0.5 & 20 & 30 & 34 & 34 & \bst{35} & 0.27 & 0.04 \\
Quadratic $\times$0.25 & 21 & 36 & 45 & \bst{55} & \bst{55} & 0.27 & 0.02 \\
Quadratic $\times$0.5$^\dagger$ & 16 & -- & \bst{38} & 29.5 & 29 & 0.27 & 0.01 \\
\multicolumn{8}{@{}l}{\textit{LeWM Cube}} \\
Smooth $\times$0.25 & 58.0 & -- & \bst{71.3} & 63.3 & 63.3 & 0.27 & 0.01 \\
Smooth $\times$0.5 & 55.3 & -- & \bst{66.0} & 60.0 & 60.0 & 0.27 & 0.00 \\
Smooth $\times$1 & 49.3 & -- & 60.0 & \bst{63.3} & \bst{63.3} & 0.27 & 0.00 \\
Quadratic $\times$0.25 & 52.7 & -- & \bst{74.0} & 68.0 & 68.0 & 0.27 & 0.00 \\
Quadratic $\times$0.5 & 51.3 & -- & \bst{70.0} & 60.7 & 60.7 & 0.27 & 0.00 \\
Quadratic $\times$1 & 52.7 & -- & \bst{66.7} & 60.7 & 60.7 & 0.27 & 0.00 \\
\bottomrule
\end{tabular}
\end{table}

The stopping rules from the literature do not recover the success that a persistent error costs.
Under the smooth field at 0.5 noise units, the convergence stop in its published and label-free forms reaches 20\%, the trust-region stop 17\%, and the elite-variance stop 19\%, against 20\% for the default and 35\% for RAP with 0.27 of the passes.
These rules run the full or nearly the full budget, because the injected error keeps the predicted gain large.
Under the weaker field at 0.25 noise units, where the progress share of 0.13 stays above $\tau$, every rule including RAP runs about the full budget and reaches 20\% to 37\%.

\noindent\textbf{The two constants of the progress check.}
\label{supp:progress_constants}
On the first 20 executed plans, the progress share is 0.04 on LeWM Cube; 0.97, 0.99, and 0.81 on LeWM PushT, LeWM Reacher, and DINO-WM PushT; 0.90 and 0.93 on PointMaze and Wall; and 0.13, 0.04, 0.02, and 0.01 under the four added persistent errors of Table~\ref{tab:persistent}.
Every threshold from 0.06 to 0.13 makes the same decisions on all ten settings as $\tau=0.1$.
To check the short depth without Cube, we compare fixed depths of 3, 5, 8, and 10 rounds on the 30 development starts of each added-error condition, with the four conditions weighted equally: 8 rounds succeed most often (61 of 120), and 5 rounds come second (57).
With $k_{\mathrm s}=8$, RAP reaches 73.8\% on Cube's 450 test starts against 71.8\% for the default (17 starts rescued, 8 lost) with 0.27 of the default forward passes; no Cube result entered this choice.

\subsection{The transferred resolution}
\label{supp:transfer}\label{app:leave_out}

\noindent\emph{Design.}
The transferred resolution of the stopping rule is read by leaving the encoder family of the target setting out: its resolution is the geometric mean, over the settings of the other families, of each setting's fitted resolution in units of its own $\hat\sigma$ (0.018 for the LeWM family, 0.011 for the DINOv2-based settings), taken at the common exponent of those other settings.
Each step of the held-out setting counts as a hit when the sign of ``predicted gain at or above the resolution'' agrees with the sign of the real gain.
The target setting contributes no measurement to the resolution.
On the four settings of the main table, the transferred resolution gives the sign of the real gain on a median 0.95 of their steps, 42 of the 44 steps pooled (Table~\ref{tab:leave_out_settings}).

\begin{table}[tp]
\centering
\caption{\textbf{Leaving the encoder family out, the transferred resolution predicts the sign of the real gain on a median 0.95 of the steps of the main-table settings.} The resolution of the held-out setting is the geometric mean, over the settings of the other families, of each setting's fitted resolution in units of its own $\hat\sigma$ (0.018 for the LeWM tasks, 0.011 for the DINOv2-based settings), read at the common exponent $p$ of those settings; sign agr.: share of the setting's steps whose real gain has the sign that the predicted gain against the resolution gives. Median over the four settings 0.95; all 44 steps pooled, 42 hits (0.95). The resolution ratios do not depend on the decay rate.}
\label{tab:leave_out_settings}
\scriptsize
\setlength{\tabcolsep}{3pt}
\begin{tabular}{@{}lrrr@{}}
\toprule
Held-out setting & $p$ & Steps & Sign agr. \\
\midrule
LeWM Cube & 0.73 & 11 & 0.91 \\
LeWM PushT & 0.73 & 11 & 1.00 \\
LeWM Reacher & 0.73 & 11 & 1.00 \\
DINO-WM PushT & 0.61 & 11 & 0.91 \\
\bottomrule
\end{tabular}
\end{table}

\subsection{Sensitivity of the stopping round}
\label{supp:sensitivity}

\begin{figure}[tp]
\centering
\includegraphics[width=\columnwidth]{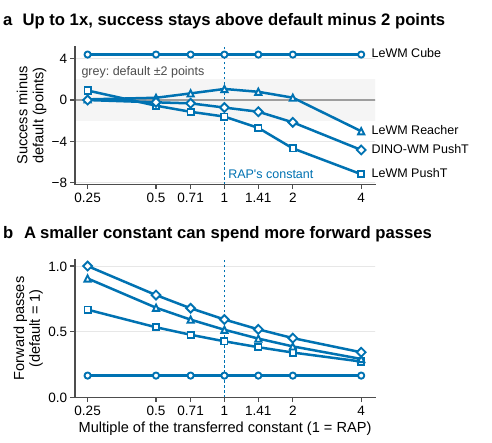}
\caption{\textbf{The stopping round keeps default-budget success for the transferred constant scaled from 0.25 to 1, and a smaller constant only costs forward passes.} Horizontal axis: multiple of the transferred resolution ratio $\hat r^\star/\hat\sigma$ (1 = the value of the stopping rule, dashed). (a)~Success minus the default budget in points (grey band: default $\pm2$ points). (b)~Forward passes per decision relative to the default budget; symbols as in (a). LeWM on 430 development starts, DINO-WM PushT on 3{,}000 single-plan records.}
\label{fig:sensitivity}
\end{figure}

\noindent\textbf{Scaling the transferred constant.}
Multiplying the transferred ratio $\hat r^\star/\hat\sigma$ by 0.25, 0.5, 0.71, 1, 1.41, 2, and 4 moves the stopping round, the success, and the forward passes as Fig.~\ref{fig:sensitivity} shows.
From 0.25 to 1 times the transferred value, all four settings with a closed-loop or single-plan curve, LeWM Cube, PushT, and Reacher on 430 starts and DINO-WM PushT on 3{,}000 records, keep success within 2 points of the default budget or above it, and on the 450 new starts of each LeWM task success stays in the band or above it as well.
On Cube the estimate is censored at every multiple. For this reason, RAP keeps the budget and the progress check cuts it to the short search throughout.
A smaller constant moves the stopping round deeper and only spends more forward passes.
A larger constant moves the stopping round in front of the resolution, toward the ablation row that stops at one noise unit (main Table~\ref{tab:rap_ablation}), which is about 56 times the transferred value on LeWM; both directions show that the rounds between one noise unit and the resolution still pay.

\noindent\textbf{Number of decisions in the estimate.}
The estimate uses the first 20 decisions of the new task.
Resampling the 20 decisions with replacement 2{,}000 times and re-estimating $\hat\sigma$, $k_{\mathrm a}$, and $\gamma$ each time moves the stopping round within the quartiles of Table~\ref{tab:resample}, and the mean success over the draws stays within 2 points of the default budget on all four settings.

\begin{table}[tp]
\centering
\caption{\textbf{Resampling the 20 estimation decisions keeps the mean success within 2 points of the default budget on all four settings.} 2{,}000 draws of 20 decisions with replacement; each draw re-estimates the stopping round with the rule of Algorithm~\ref{alg:rap} and reads success on the curve of the same records at that round, mixing the two neighbouring round counts. The LeWM rows use the 430 development starts per task and the DINO-WM row the 3{,}000 single-plan records. This means that the Cube gain differs from the $+2.0$ of main Table~\ref{tab:rap_main}, which uses 450 new starts. On Cube 99.95\% of the draws give a censored estimate, the progress check cuts 97.95\% of the draws to the eight-round short search, and the other draws pass the check and keep the budget. Stopping round: 25th, 50th, and 75th percentiles over the draws; last column: mean success over the draws minus the default budget, in points; records: starts or single-plan records.}
\label{tab:resample}
\scriptsize
\setlength{\tabcolsep}{4pt}
\begin{tabular}{@{}l r r@{}}
\toprule
Setting (records) & Stopping round & Success $-$ default \\
\midrule
LeWM Cube (430) & 8.00 / 8.00 / 8.00 & $+3.6$ \\
LeWM PushT (430) & 12.06 / 13.50 / 15.05 & $-1.6$ \\
LeWM Reacher (430) & 11.14 / 15.54 / 23.53 & $-0.3$ \\
DINO-WM PushT (3{,}000) & 16.80 / 18.29 / 20.01 & $-0.7$ \\
\bottomrule
\end{tabular}
\end{table}

\subsection{Comparison with rules that use labels or resets}
\label{supp:zerolabel}

Table~\ref{tab:zero_label} sets RAP beside stopping rules that need outcome labels or resets, on the same starts and seeds, and counts what each rule needs per new setting.
RAP uses 20 plan executions, no reset, and no outcome label.
The rule calibrated on development outcomes, a multiple of the anchor round fitted once on ten development settings, keeps the three tasks within two points of the default budget, as RAP does, and pays for it with 2{,}002 outcome labels shared by those settings; RAP uses none.
The reset-based estimate replays each plan at every allowed round count from the restored decision state: 240 plan executions and 220 resets for LeWM's 12 allowed round counts.
The depth tuned on labels picks, for each setting, the fixed round count with the highest success on 20 labeled development episodes, disjoint from the test starts, with ties going to the shallower count, and reads its test success from the fixed-depth runs on the same test starts and seeds as the other rules. It picks 3, 10, 10, and 15 rounds on LeWM Cube, PushT, and Reacher and on DINO-WM PushT, and 5 and 9 rounds on PointMaze and Wall; on PointMaze and Wall the development episodes were planned with 30 rounds and the test with 10, and the first 10 rounds of both compute the same plans. Twenty episodes rank depths whose success differs by a few points only loosely: the tuned depth stays within two points of the default on four of the six settings and falls 2.9 and 8.2 points short on PushT and PointMaze (Tables~\ref{tab:rap_main} and~\ref{tab:deep_pays}), while RAP, with no label, stays within two points on all six.

\begin{table*}[t]
\centering
\caption{\textbf{RAP against stopping rules that need outcome labels or resets: success (\%) / forward passes per decision relative to the default budget, on the same starts and seeds, with the executions, resets, and outcome labels of each rule.} RAP: Eq.~\eqref{eq:depth} with $\hat\sigma$, $k_{\mathrm a}$, and $\gamma$ estimated from the default-budget plans of the same 20 decisions and the transferred resolution ratio (0.018 for the LeWM tasks, 0.011 for the DINOv2-based ones). Reset-based estimate: the same formula with the resolution fitted from the predicted gains and the drift amplitudes of the 20 decisions, replayed from restored states. $\gamma$ fixed near 2.24: six times the anchor round of the same 20 decisions, the stopping round of Eq.~\eqref{eq:depth} with the decay rate fixed near 2.24 (the row of main Table~\ref{tab:rap_ablation} fixes it at 2.24, 6.03 anchor rounds). Outcome-calibrated stop: a multiple of the anchor round (5 for LeWM) fitted once on the development outcomes of ten settings, at the nearest allowed round count, the deeper one on a tie. On LeWM Cube the estimate is censored. As a result, RAP and the two other estimates keep the budget and the progress check cuts it to the eight-round short search on both start sets. Default: the released 30 rounds. Last column: success of RAP minus default in points; all six rows lie within the 2-point tolerance or above. Forward passes count from the decisions after the estimate; the 20 estimation decisions run at the default budget and add 0.01 to 0.03 of the default budget's passes on LeWM. The 450 new starts per task are those of Table~\ref{tab:rap_main} and share no start with the 430 development starts. --: the outcome-calibrated stop was not run on the 450 new starts.}
\label{tab:zero_label}
\scriptsize
\renewcommand{\arraystretch}{1.05}
\setlength{\tabcolsep}{4pt}
\begin{tabular}{@{}l r r r r r r@{}}
\toprule
Setting (starts) & RAP & \shortstack{Reset-based\\estimate} & \shortstack{$\gamma$ fixed near\\2.24 ($6\,k_{\mathrm a}$)} & \shortstack{Outcome-calibrated\\stop} & Default & RAP $-$ default \\
\midrule
LeWM Cube (430) & 69.5 / 0.26 & 69.5 / 0.26 & 69.5 / 0.26 & 69.5 / 0.26 & 65.8 / 1.00 & $+3.72$ \\
LeWM PushT (430) & 84.7 / 0.43 & 80.6 / 0.32 & 87.1 / 0.70 & 87.2 / 0.67 & 86.3 / 1.00 & $-1.60$ \\
LeWM Reacher (430) & 84.6 / 0.52 & 77.5 / 0.24 & 84.1 / 0.60 & 84.7 / 0.50 & 83.5 / 1.00 & $+1.08$ \\
\midrule
LeWM Cube (450 new) & 73.8 / 0.27 & 73.8 / 0.27 & 73.8 / 0.27 & -- & 71.8 / 1.00 & $+2.0$ \\
LeWM PushT (450 new) & 86.2 / 0.43 & 81.5 / 0.27 & 88.7 / 0.70 & -- & 87.1 / 1.00 & $-0.9$ \\
LeWM Reacher (450 new) & 87.8 / 0.52 & 82.9 / 0.29 & 85.6 / 0.60 & -- & 85.6 / 1.00 & $+2.2$ \\
\midrule
\multicolumn{7}{@{}l}{\textit{Cost of the estimate per new setting}} \\
Plan executions & 20 & 240 & 20 & 20 & 0 & \\
State resets & 0 & 220 & 0 & 0 & 0 & \\
Development outcome labels & 0 & 0 & 0 & 2{,}002 & 0 & \\
\bottomrule
\end{tabular}
\end{table*}

\section{Main Table and Budget}
\label{supp:maintable}

This section backs Secs.~\ref{sec:main_comparison} and~\ref{sec:ablation}.
It gives the protocol of Table~\ref{tab:rap_main} (Sec.~\ref{supp:protocol}), the closed-loop RAP runs and planning times (Sec.~\ref{supp:closedloop}), the budget sweep (Sec.~\ref{supp:sweep}), and the ablation (Sec.~\ref{supp:ablation}).

\subsection{Protocol of Table~\ref{tab:rap_main}}
\label{supp:protocol}\label{app:table1_protocol}

\begin{figure*}[tp]
\centering
\includegraphics[width=\textwidth]{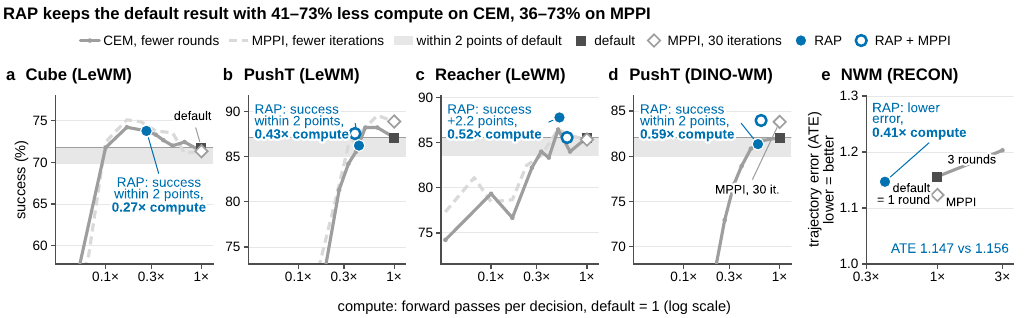}
\caption{\textbf{RAP keeps the default result with 41\% to 73\% fewer forward passes on CEM, 36\% to 73\% on MPPI, and 59\% on real-world navigation.} (a--d)~Success against compute relative to the default of 30 CEM rounds (log scale); grey band: within 2 points of the default; grey square: the default; open diamond: MPPI at 30 iterations; filled and open blue: RAP and RAP + MPPI. (e)~NWM on 100 RECON queries: more rounds do not lower the trajectory error, RAP keeps it (ATE 1.147 against 1.156) with 0.41 of the compute, and MPPI is shown at its default budget.}
\label{fig:frontier}
\end{figure*}

Fig.~\ref{fig:frontier} places every row of Table~\ref{tab:rap_main} on the curve of success against compute.

\noindent\textbf{Notes to main Table~\ref{tab:rap_main}.}
\begin{itemize}[leftmargin=*,nosep]
\item \emph{Default budget.} 30 rounds, 15 on Meta-World and RoboCasa, and 10 on PointMaze and Wall. On Meta-World and RoboCasa, RAP estimates at every decision with the settings of the other tasks. RoboCasa runs in closed loop on 255 episodes, with success within 0.15\,m.
\item \emph{Starts.} 450 per LeWM task, 3{,}000 recorded on DINO-WM PushT (elite-variance stop: 1{,}000 of one seed, where the default also reaches 82.1\%), and 500 on PointMaze and Wall.
\item \emph{Convergence stop.} The threshold of~\cite{zhang2026knowing} on the raw gain. The published version uses its smoothed elite cost, with the threshold set on 50 labeled development starts.
\item \emph{RAP + restarts.} Independent searches of RAP's rounds up to the default compute.
\item \emph{Best fixed rounds.} Chosen with test labels (Meta-World Reach: 3 rounds).
\item \emph{Per-decision RAP with development labels.} Cap and short search chosen by success on development episodes. Table~\ref{tab:zero_label} compares RAP with the rules that use success labels or resets.
\item \emph{Trust-region stop.} On Meta-World and RoboCasa, it ends the episode after 15 and 5 of the 100 and 60 environment steps, before the task is done, and its success therefore falls 48.0 and 60.8 points below the default. Every plan it executes runs the full search, which keeps its forward passes per decision at 1.00.
\item \emph{Intervals.} The same-start intervals of the 12 closed-loop tests are in Table~\ref{tab:samestart12}.
\end{itemize}

\noindent\textbf{Starts.}
Every row compares the methods on the same starts and seeds.
The starts are 450 new starts per LeWM task.
The 430 development starts per LeWM task, disjoint from the new starts, serve the development readings.
The DINO-WM PushT row scores 3{,}000 single-plan records (1{,}000 starts drawn from the task's initial-state distribution times 3 seeds, each with its outcome at every allowed round count), and the other rows are closed-loop episodes.

\noindent\textbf{Rules.}
The label-free stopping rules on CEM are grouped apart from the other planners.
\begin{itemize}[leftmargin=*,nosep]
\item \emph{Fixed 5 rounds} runs five rounds everywhere.
\item \emph{Half budget} runs $\lceil B/2\rceil$ rounds for a default budget of $B$ rounds (15 rounds on each of the four rows).
\item \emph{MPPI} runs at the 30 iterations of its library default (Sec.~\ref{supp:mppi}), and RAP + MPPI applies the same estimate to MPPI's iterations.
\item \emph{Conv.\ stop} ends the search, from round 2 on, once the predicted improvement of the elite-mean plan stays below $10^{-2}$ of the initial predicted cost for two consecutive rounds. The cost-stall variant of Table~\ref{tab:cost_stall} smooths the elite cost first and uses the same $10^{-2}$.
\item \emph{Published convergence stop}, listed with the rules that use success labels, runs this cost-stall rule in closed loop with its threshold chosen per task from $10^{-2}$, $3\times10^{-2}$, and $10^{-1}$ on 50 labeled development starts, the cheapest within two points of the default (Sec.~\ref{supp:stall}).
\item \emph{Trust-region stop} ends planning for the rest of the episode once the ratio of the actual to the predicted decrease of the executed segment falls below its threshold~\cite{conn2000trust}. It computes the ratio before each replan, and every plan it executes therefore runs the full budget.
\item \emph{Elite-variance stop} ends the search once the spread of the elite candidates falls below a threshold, the continuous form of the cross-entropy method's stop once its sampling distribution degenerates~\cite{deboer2005tutorial}. The threshold is set per setting on development starts, from the spread that the default search reaches at its last round of the first decision. On DINO-WM PushT, it is scored on the 1{,}000 records of one seed and compared with the default on the same records (82.1\%).
\item \emph{Oracle depth} is the cheapest constant round count whose success on the test starts themselves lies within two points of the default budget, shown because it uses test labels (3, 12, and 10 rounds on the new Cube, PushT, and Reacher starts). On the 3{,}000 DINO-WM PushT records, it is 15 rounds (80.8\% against the default 82.1\%), where Fixed 5 rounds reaches 60.9\% and Half budget (15 rounds) 80.8\%.
\end{itemize}

\noindent\textbf{RAP cells.}
\begin{itemize}[leftmargin=*,nosep]
\item \emph{LeWM PushT and Reacher.} RAP runs in closed loop at the stopping round that the estimate gives, mixing the two allowed round counts around it per decision (Table~\ref{tab:closed_loop}).
\item \emph{LeWM Cube.} At every budget, 17 to 20 of the 20 plans gain less than one noise unit in their first round. The estimate is therefore censored, RAP keeps the budget, and the progress check, with progress shares of 0.035 to 0.051, cuts it to the short search. As a result, RAP on Cube runs in closed loop at eight CEM rounds. The five-round version, set on Cube, reads 74.2\% at 0.17 (closed-loop runs at five CEM rounds and five MPPI iterations).
\item \emph{Cube starts already at the goal.} On 181 of the 450 Cube starts, the cube already lies at the goal in the first observation, and every rule succeeds there. On the other 269 starts, the default reaches 52.8\% and eight rounds 56.1\%.
\item \emph{Compute.} RAP's forward passes relative to the default budget are the stopping round over the default budget, taken per decision after the estimate. The 20 estimation decisions run at the default budget once per task and are costed as 20 executions, 0 resets, and 0 labels. On DINO-WM PushT, whose cells score 3{,}000 single-plan records, the 20 estimation records are among the scored records.
\item \emph{Estimated quantities.} $\hat\sigma$, $k_{\mathrm a}$, and $\gamma$ come from the same 20 plans, and $\hat r^\star/\hat\sigma$ is the geometric mean over the other encoder families, which means that the target task contributes no measurement to it.
\item \emph{Fractional stopping rounds.} A stopping round between two allowed round counts runs as a mixture of the two neighbours, using the upper count at each decision with the probability that makes the mean equal the stopping round. The other rows that fall between two allowed round counts take the weighted mean of the two neighbouring round counts on the same records, which equals the expected success of the mixture on single-plan records and approximates it in closed loop.
\item \emph{DINO-WM PushT.} Each single-plan record carries its outcome at every allowed round count, and RAP is therefore read as the exact expectation of the mixed rule on the 3{,}000 records. Drawing the mixture once per record gives the same success.
\end{itemize}

\noindent\textbf{Last columns.}
The last three columns lower the default budget $B$ of the three LeWM settings to 20, 15, and 10 rounds, which gives 12 setting--budget tests, each a closed-loop run of every rule on the same 450 starts (Sec.~\ref{supp:sweep}); forward passes are relative to $B$.
The largest drop is the largest gap below the default run at the same $B$, and a test is kept when its success is at most 2.0 points below that run.
The four budgets of DINO-WM PushT read single-plan records, some by interpolation between round counts, and are listed apart in Sec.~\ref{supp:sweep}.

\noindent\textbf{Rank correlation.}
Across the six settings of Tables~\ref{tab:rap_main} and~\ref{tab:deep_pays} (LeWM Cube, PushT, and Reacher, and DINO-WM PushT, PointMaze, and Wall), the round count that RAP runs ranks with the round at which the real gain peaks: the Spearman correlation, with tied ranks averaged, is 0.79.
The peak is the round within the budget at which the setting's cumulative real gain (the predicted gain minus the drift, summed over the rounds) first peaks.
The six settings read 8 against 6 (on Cube the estimate is censored and the progress check sets the eight-round short search), 12.83 against 20, 15.46 against 20, 17.80 against 15, 10 against 10, and 10 against 9 rounds; the same correlation holds with both rounds taken as fractions of the budget.

\subsection{Closed-loop RAP runs and planning time}
\label{supp:closedloop}

\noindent\textbf{Closed-loop runs and interpolated readings.}
\begin{itemize}[leftmargin=*,nosep]
\item \emph{Runs.} RAP and RAP + MPPI on LeWM PushT and Reacher run in closed loop at the stopping round that the estimate gives, and RAP on Cube runs in closed loop at the eight rounds where the progress check stops.
\item \emph{Fractional rounds.} A stopping round between two allowed round counts runs as a per-decision mixture of the two counts (CEM: 12 and 15, 15 and 20 rounds on PushT and Reacher; MPPI: 11 and 12, 18 and 19 iterations). Interpolating on the fixed-depth curves of the same starts approximates this mixture, and Table~\ref{tab:closed_loop} lists both readings, which differ by $-0.41$ to $+1.56$ points.
\item \emph{Result.} On the 450 new starts per LeWM task, RAP runs 8, 12.83, and 15.46 rounds and reads 73.8\%, 86.2\%, and 87.8\% at 0.27, 0.43, and 0.52 of the forward passes, against the default's 71.8\%, 87.1\%, and 85.6\%. On PushT and Reacher, RAP + MPPI reads $+0.4$ and $0.0$ points relative to the default CEM at 0.39 and 0.62 of its forward passes.
\end{itemize}

\begin{table*}[t]
\centering
\caption{\textbf{RAP's closed-loop runs and the interpolated readings on the 450 new starts agree within 1.6 points.} LeWM PushT and Reacher, where the stopping round lies between two allowed counts. Success in percent; differences in points; closed minus default is taken against the default CEM of 30 rounds (392 and 385 of 450); resc./lost: starts that the row solves and default misses, and the reverse (closed-loop counts; expected counts for the interpolation); passes: forward passes per decision relative to the default 9{,}000, measured in the closed-loop run and nominal (stopping round over the default budget).}
\label{tab:closed_loop}
\scriptsize
\setlength{\tabcolsep}{2.5pt}
\renewcommand{\arraystretch}{1.1}
\begin{tabular}{@{}l l r l r r r r r r r r@{}}
\toprule
Planner & Task & \shortstack{Stop.\\round} & \shortstack{Mixed counts\\(weight on upper)} & \shortstack{Closed-loop\\success} & \shortstack{Interp.\\success} & \shortstack{Closed\\$-$ interp.} & \shortstack{Closed\\$-$ default} & \shortstack{Resc./lost\\(closed)} & \shortstack{Resc./lost\\(interp.)} & \shortstack{Passes\\(closed)} & \shortstack{Passes\\(nominal)} \\
\midrule
CEM & LeWM PushT & 12.83 & 12 and 15 (0.275) & 388 / 450 (86.22) & 86.29 & $-$0.07 & $-$0.89 & 18 / 22 & 17.8 / 21.5 & 0.4292 & 0.4275 \\
CEM & LeWM Reacher & 15.46 & 15 and 20 (0.092) & 395 / 450 (87.78) & 86.22 & $+$1.56 & $+$2.22 & 35 / 25 & 32.2 / 29.2 & 0.5169 & 0.5154 \\
\midrule
MPPI & LeWM PushT & 11.68 & 11 and 12 (0.679) & 394 / 450 (87.56) & 86.89 & $+$0.66 & $+$0.44 & 19 / 17 & 22.0 / 23.0 & 0.3896 & 0.3893 \\
MPPI & LeWM Reacher & 18.63 & 18 and 19 (0.628) & 385 / 450 (85.56) & 85.96 & $-$0.41 & $+$0.00 & 37 / 37 & 37.4 / 35.5 & 0.6205 & 0.6209 \\
\bottomrule
\end{tabular}
\end{table*}

\noindent\textbf{Planning time on the same GPU.}
At each of 50 decisions per task, the default 30 rounds and RAP's round count are planned from the same observation on the same GPU, and only RAP's action is executed. The ratio of their times follows the forward passes (Table~\ref{tab:same_gpu_timing}).

\begin{table*}[tp]
\centering
\caption{\textbf{Median planning time per decision on the same GPU.} Control frequency adds the measured environment and observation time of each decision to the planning time. The Cube row times RAP's eight-round short search after the progress check, with 6 to 9 other processes on the same GPU.}
\label{tab:same_gpu_timing}
\scriptsize
\setlength{\tabcolsep}{2.4pt}
\begin{tabular}{@{}l l c r r r r r@{}}
\toprule
Task & GPU & RAP rounds & Default (ms) & RAP (ms) & Ratio & Default (Hz) & RAP (Hz) \\
\midrule
LeWM Cube & B200 & 8 & 3992 & 996 & 0.25 & 0.20 & 0.58 \\
LeWM PushT & RTX PRO 6000 & 12 and 15 & 4369 & 1784 & 0.41 & 0.16 & 0.27 \\
LeWM Reacher & B200 & 15 and 20 & 3552 & 1840 & 0.52 & 0.17 & 0.24 \\
\bottomrule
\end{tabular}
\end{table*}

\subsection{Budget sweep}
\label{supp:sweep}\label{app:budget_sweep}

\begin{figure}[tp]
\centering
\includegraphics[width=\columnwidth]{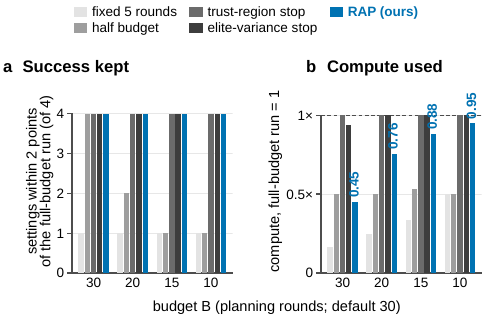}
\caption{\textbf{RAP keeps success at every budget, and it saves compute where the budget has room.} The budget $B$ is lowered from the default of 30 planning rounds to 20, 15, and 10 on the four settings. (a)~Settings whose success is at most 2 points below the full-budget run at the same $B$: RAP, the trust-region stop, and the elite-variance stop keep all four at every budget, half the budget keeps all four only at $B=30$, and five rounds keeps one. (b)~Compute relative to the full-budget run, averaged over the four settings: RAP uses 0.45 at $B=30$ and runs closer to the full budget as $B$ approaches its stopping round, while the two other rules that keep all four run the full budget or nearly all of it.}
\label{fig:budget_sweep}
\end{figure}

To test whether RAP depends on the default budget, we lower the budget $B$ of every setting to 20, 15, and 10 rounds and ask which rules keep the success of the default run at the same $B$ (Fig.~\ref{fig:budget_sweep}).
\begin{itemize}[leftmargin=*,nosep]
\item \emph{Protocol.} On the three LeWM settings, every rule runs in closed loop at each budget on the same 450 starts and seed. The default, half the budget, and fixed five and eight rounds are fixed-depth runs, and the convergence, trust-region, and elite-variance stops run their own stopping tests. RAP re-estimates $\hat\sigma$, $k_{\mathrm a}$, and $\gamma$ from the first $B$ rounds of the same 20 decisions and keeps the transferred constant. A setting counts as kept when its success is at most 2.0 points below the default run at the same $B$.
\item \emph{Result.} RAP keeps all 12 tests at 0.71 of the compute and never trails the best rule of a test by more than 2.7 points. The trust-region and elite-variance stops keep all 12 at 1.00 and 0.98 of the compute, and every rule that saves at least a third of the compute keeps at most 7.
\item \emph{Thresholds of the other rules.} Moving the threshold of another label-free rule moves it along the same trade-off between kept tests and compute, and none of the swept thresholds keeps all 12 tests below 0.9 of the compute.
\item \emph{Same-start intervals.} We resample starts with replacement 10{,}000 times, keeping the four budgets of a start together (Table~\ref{tab:samestart12}). Pooled over the 5{,}400 start--budget combinations, RAP is the only label-free rule with more successes than the default. RAP's one-sided 95\% lower bound on the change stays above $-2$ points in 10 of the 12 tests, whereas the other rules reach at most 5. The two exceptions are PushT at 20 and 30 rounds ($-2.00$ and $-3.11$), the setting whose success keeps rising past RAP's stopping round.
\end{itemize}

\begin{table*}[tp]
\centering
\caption{\textbf{Pooled over the 12 closed-loop budget tests, RAP is the only label-free rule that succeeds more often than the default.} 5{,}400 start--budget combinations (LeWM Cube, PushT, and Reacher, budgets 30, 20, 15, and 10, 450 starts each); the default succeeds on 4{,}398. Resc./lost: start--budget combinations that the rule rescues or loses against the default; change: pooled success change in points; 95\% interval: resampling whole starts, 10{,}000 draws; LB${}>{-2}$: tests, of 12, whose one-sided 95\% lower bound on the change lies above $-2$ points; Comp.: mean forward passes relative to the default.}
\label{tab:samestart12}
\scriptsize
\setlength{\tabcolsep}{2.5pt}
\begin{tabular}{@{}l r r r c r r@{}}
\toprule
Rule & Successes & Resc./lost & Change & 95\% interval & LB${}>{-2}$ & Comp. \\
\midrule
Half budget & 4{,}255 & 238/381 & $-2.65$ & $[-3.48, -1.80]$ & 5 & 0.51 \\
Fixed 5 rounds & 3{,}960 & 253/691 & $-8.11$ & $[-10.07, -6.22]$ & 4 & 0.31 \\
Fixed 8 rounds & 4{,}272 & 243/369 & $-2.33$ & $[-3.83, -0.87]$ & 4 & 0.50 \\
Convergence stop, raw gain & 4{,}333 & 239/304 & $-1.20$ & $[-2.57, +0.20]$ & 4 & 0.47 \\
Trust-region stop & 4{,}340 & 8/66 & $-1.07$ & $[-1.59, -0.59]$ & 5 & 1.00 \\
Elite-variance stop & 4{,}389 & 363/372 & $-0.17$ & $[-1.59, +1.26]$ & 4 & 0.98 \\
\rowcolor{rapbg} RAP & 4{,}432 & 131/97 & $+0.63$ & $[-0.07, +1.31]$ & 10 & 0.71 \\
\bottomrule
\end{tabular}
\end{table*}

\subsection{PointMaze and Wall}
\label{supp:deeppays}

On DINO-WM's PointMaze and Wall, every one of the default 10 rounds still pays. For this reason, a stopping rule must keep the budget (main Sec.~\ref{sec:budget}).
Table~\ref{tab:deep_pays} lists the rules on 500 new starts per task: RAP keeps the full budget and the default success, while the half-budget rule and the convergence stop lose 8 to 16 points.
The estimate from the first 20 plans gives stopping rounds of 16.1 and 22.4, above the budget of 10 (Table~\ref{tab:deep_estimate}).
The published convergence stop, with its threshold chosen on 50 labeled starts, reaches 80.6\% on PointMaze with 0.94 of the passes and 61.4\% on Wall with 0.80, 5.2 points below the default on Wall (no start rescued, 26 lost).

\begin{table}[tp]
\centering
\caption{\textbf{On tasks where deeper search pays, RAP keeps the full budget and the default success, while the half-budget rule and the convergence stop lose 8 to 16 points.} Success (\%) and forward passes per decision relative to the default budget of 10 rounds, on 500 new starts per task with DINO-WM's released configuration. At this budget, half the budget and five rounds are the same rule. Tuned on 20 labeled episodes: the fixed depth with the highest success on 20 labeled development episodes (5 and 9 rounds). Bold: best.}
\label{tab:deep_pays}
\footnotesize
\setlength{\tabcolsep}{2.8pt}
\renewcommand{\arraystretch}{1.13}
\begin{tabular}{@{}l cc @{\hspace{8pt}} cc@{}}
\toprule
 & \multicolumn{2}{c}{DINO-WM PointMaze} & \multicolumn{2}{c}{DINO-WM Wall} \\
\cmidrule(lr){2-3}\cmidrule(l){4-5}
Method & Succ.$\uparrow$ & Comp.$\downarrow$ & Succ.$\uparrow$ & Comp.$\downarrow$ \\
\midrule
Default, 10 rounds & \textbf{81.2} & 1.00 & \textbf{66.6} & 1.00 \\
Half budget (5 rounds) & 73.0 & 0.50 & 50.4 & 0.50 \\
Convergence stop~\cite{zhang2026knowing} & 71.2 & 0.73 & 53.0 & 0.66 \\
Trust-region stop~\cite{conn2000trust} & \textbf{81.2} & 1.00 & \textbf{66.6} & 1.00 \\
Tuned on 20 labeled episodes & 73.0 & 0.50 & 66.0 & 0.90 \\
\rowcolor{rapbg} \textbf{RAP (ours)} & \textbf{81.2} & 1.00 & \textbf{66.6} & 1.00 \\
\bottomrule
\end{tabular}
\end{table}

\subsection{Ablation}
\label{supp:ablation}

Main Table~\ref{tab:rap_ablation} reads the 450 new starts of Table~\ref{tab:rap_main}, and the ablation on the 430 development starts of each task keeps the same ordering of the parts: the full rule holds the success of every task within two points of the default budget or above it; the decay rate sets how much the rule saves, since fixing it at a slow 0.5 returns the default 30 rounds and fixing it at a typical 2.24 keeps success at more forward passes on PushT and Reacher; and fixing the noise unit or measuring from reset states gives up success on PushT or Reacher.
Every row except the one without the progress check keeps the check; on Cube the estimate is censored. This means that each of these rows keeps the budget and the check cuts it to the short search, read on the closed-loop record of eight rounds on both the new and the development starts.

\noindent\emph{Fixed decay rate.} The decay rate is fixed at a slow 0.5, or at a typical 2.24, a value inside the range of decay rates measured on the LeWM tasks.
At 2.24 the stopping round is $k_{\mathrm a}\cdot56^{1/2.24}$, about six anchor rounds: 21.11 and 18.10 rounds on PushT and Reacher.
On the 450 new starts this row reads 73.8\%, 88.7\%, and 85.6\% in closed loop at 0.27, 0.70, and 0.60 of the forward passes (PushT 13 rescued and 6 lost, Reacher 27 and 27); averaged over the three tasks it spends 0.52 of the forward passes, against 0.40 for the full rule.
\noindent\emph{Fixed noise unit.} The noise unit takes one central value for all tasks, with the anchor round at the family median, 3.
\noindent\emph{Measurement from reset states.} Each plan is replayed at every allowed round count from restored states, which costs 240 plan executions and 220 resets in place of 20 executions and none.
On the 450 new starts this row ends at 0.27, 0.27, and 0.29 of the forward passes with success 73.8, 81.5, and 82.9, which is 5.6 points below the default budget on PushT and 2.7 points below on Reacher (default 71.8, 87.1, 85.6); on the 430 development starts the same rows read 69.5, 79.0, and 80.4.
The resolution that the replays give is 4.10 and 4.04 times the transferred one on PushT and Reacher, and the stopping round falls with the resolution to the power of $-0.32$ and $-0.41$, to 8.14 and 8.76 rounds.

\noindent\emph{Stopping at one noise unit.} The row of main Table~\ref{tab:rap_ablation} runs the planner at the anchor round $k_{\mathrm a}$ of the estimate (3.5 and 3 rounds on PushT and Reacher) with no factor from the resolution, and reads success on the nine allowed round counts of the same 450 new starts by the same interpolation; on Cube the estimate is censored. As a result, the row keeps the budget and the progress check cuts it to eight rounds, as in the full rule.

\section{Other Planners and Navigation}
\label{supp:other}

This section backs Sec.~\ref{sec:other_planners}.
It gives the MPPI configuration and the estimate on MPPI's iterations (Sec.~\ref{supp:mppi}) and the navigation results of NWM on RECON and SCAND (Sec.~\ref{supp:nwm}).

\subsection{MPPI}
\label{supp:mppi}\label{app:mppi_detail}

\noindent\textbf{Configuration.}
MPPI~\cite{williams2017mppi} runs through the solver of the stable-worldmodel library with 300 candidates, 30 elites, an initial standard deviation of 1, and the library default of 30 iterations, which is 9{,}000 forward passes per decision, the same count as the default CEM through the same counting evaluator.
This is the MPPI of main Table~\ref{tab:rap_main} on LeWM and DINO-WM PushT; on Meta-World, RoboCasa, PointMaze, and Wall the table uses the official MPPI planner of the JEPA-WMs release at the setting's default iteration count (300 samples, 10 elites, temperature 0.5), and on RoboCasa its initial standard deviation and action bounds follow the default CEM configuration, because the class default of 2.0 far exceeds the kitchen action bounds.
The update weights the candidates of an iteration by cost with a temperature equal to a base times the standard deviation of the 300 candidate costs, and updates the mean and the standard deviation together, with the standard deviation clipped to $[0.05, 2]$.
The temperature base is chosen on 50 development starts from $\{0.5, 1, 2\}$ at ten iterations: 2 for Cube, 1 for PushT, and 2 for Reacher.
No outcome enters the iteration count.
The 30-iteration column of main Table~\ref{tab:rap_main} is the planner at its own default budget.

\noindent\textbf{Success against iterations.}
On the 450 new starts, the success of MPPI on Cube rises to its highest value at 5 iterations and falls by 3.8 points at 30, and on PushT and Reacher it rises to 20 and 15 iterations and stays within 1.1 points of that value at 30.

\noindent\textbf{RAP on MPPI's iterations.}
Table~\ref{tab:mppi_rap} lists the estimate from the first 20 decisions at the 30-iteration budget, as for CEM, run on 20 starts that share no start with the 450 new starts: the noise unit, the anchor iteration, and the decay rate of the mean predicted gain fitted from iteration 3 on over the iterations of positive mean, with the transferred constant $\hat r^\star/\hat\sigma=0.0178$ of the LeWM family, unchanged from the CEM estimate.
On Cube all 20 plans gain less than one noise unit in their first iteration. This means that the estimate is censored, RAP keeps the 30 iterations, and the progress check cuts them to the eight-iteration short search. On PushT and Reacher the stopping iteration lies between two allowed iteration counts and the two neighbours are mixed per decision, as for CEM; the success columns of the table are the closed-loop runs that fill the RAP + MPPI row of main Table~\ref{tab:rap_main}, and Table~\ref{tab:closed_loop} sets them beside the interpolation on the fixed-iteration curves.
Reacher's gain decays most slowly, and its stopping iteration is the deepest of the three.
On DINO-WM PushT the same estimate, with the transferred constant of the DINOv2-based settings, stops at 19.19 of MPPI's 30 iterations, 0.64 of the forward passes, and reads 83.96\% as the exact expectation of the mixed rule on the 3{,}000 single-plan records, against 83.8\% for MPPI at 30 iterations and 82.1\% for the default CEM; this is the DINO-WM PushT cell of the RAP + MPPI row in main Table~\ref{tab:rap_main}.

\begin{table*}[t]
\centering
\caption{\textbf{RAP on MPPI's iterations: Eq.~\eqref{eq:depth} applied to the iterations of 20 estimation decisions, 450 new starts.} Passes: forward passes per decision relative to the default CEM (equal to MPPI at 30 iterations); success in percent, closed loop; differences in points against the default CEM and against MPPI at its own 30 iterations; resc./lost: starts that RAP + MPPI solves and default CEM misses, and the reverse. The $\hat\sigma$ unit is the cost unit of the task. On Cube the estimate is censored and the progress check sets the short search.}
\label{tab:mppi_rap}
\scriptsize
\setlength{\tabcolsep}{3pt}
\begin{tabular}{@{}l r r r r c r r r r r@{}}
\toprule
Task & $\hat\sigma$ & $k_{\mathrm a}$ & $\gamma$ (points) & Stopping it. & Neighbours (weight on upper) & Passes & Success & $-$ default CEM & Resc./lost & $-$ MPPI 30 it. \\
\midrule
LeWM Cube & 188.95 & censored & -- & 8 & -- & 0.267 & 74.89 & $+$3.11 & 21 / 7 & $+$3.56 \\
LeWM PushT & 9.30 & 3 & 2.97 (28) & 11.68 & 11 and 12 (0.679) & 0.389 & 87.56 & $+$0.44 & 19 / 17 & $-$1.33 \\
LeWM Reacher & 4.24 & 2 & 1.81 (16) & 18.63 & 18 and 19 (0.628) & 0.621 & 85.56 & $+$0.00 & 37 / 37 & $+$0.22 \\
\bottomrule
\end{tabular}
\end{table*}

\subsection{NWM on RECON and SCAND}
\label{supp:nwm}\label{app:nwm_main}

\noindent\textbf{The estimate on NWM.}
The reference NWM planner rolls out each of 120 candidates three times at 250 denoising steps and executes the mean of the five best.
Past what the model resolves, further rollouts of a candidate only average generation noise, and the planning rounds of NWM resolve no gain (rounds two and three gain under 0.12 comparison-noise units on every block). As a result, RAP's estimate sets the repeated rollouts of each candidate.
About 77\% of the first-rollout comparison variance persists across independent rollouts (on 40 development queries the persistent scale is 0.0731 against 0.0831 for the first rollout, a ratio of 0.88), and the margin below uses only the part that varies between rollouts of one candidate, which further rollouts average away.
Every candidate is rolled out once; a candidate whose first-round score lies within the margin $\sqrt2\,\hat\sigma_{\mathrm{gen}}$ of the fifth-best score, the elite cut, is rolled out twice more and scored by the mean of its three rollouts, and the other candidates keep their single score.
The generation-noise scale $\hat\sigma_{\mathrm{gen}}=0.0277$ and the factor 1 on the margin are fixed values; the estimate re-fits no scale or threshold, uses no outcome label, and keeps the 250 denoising steps of the default planner.
The forward passes relative to the default are the world-model forward passes of the rule over those of the default planner, $(120+2\,|C|)/360$ rollouts per query with $|C|$ the candidates inside the margin (0.41 on the new sessions; Table~\ref{tab:nwm200}).

\begin{table}[tp]
\centering
\caption{\textbf{On real-world navigation, more planning rounds raise the error, while RAP stays within 0.03 ATE of the best planner and has the lowest relative and final errors, with 0.41 of the compute.} All rows plan with the same released NWM weights. ATE, RPE: absolute and relative trajectory error; FPE: final position error at waypoint eight; all in NWM's mean step length (0.25\,m on RECON, 0.38\,m on SCAND), lower is better. Comp.: world-model rollouts per query relative to the default planner (120 candidates, 3 rollouts each). Best of 120 candidates scores every candidate once by three rollouts, with no refinement; MPPI uses temperature 0.03.}
\label{tab:nwm_recon}
\footnotesize
\setlength{\tabcolsep}{4.5pt}
\renewcommand{\arraystretch}{1.13}
\newcommand{\bst}[1]{\textbf{#1}}
\newcommand{\snd}[1]{\underline{#1}}
\begin{tabular}{@{}l cccc@{}}
\toprule
Planner on NWM & ATE$\downarrow$ & RPE$\downarrow$ & FPE$\downarrow$ & Comp.$\downarrow$ \\
\midrule
\multicolumn{5}{@{}l}{\textit{RECON, 100 official queries}} \\
1 round (default)~\cite{bar2025nwm} & 1.156 & \snd{0.346} & \snd{1.638} & 1.00 \\
2 rounds & 1.185 & 0.352 & 1.688 & 2.00 \\
3 rounds & 1.203 & 0.357 & 1.746 & 3.00 \\
Best of 120 candidates & 1.255 & 0.354 & 1.787 & 1.00 \\
MPPI~\cite{williams2017mppi} & \bst{1.123} & 0.348 & 1.650 & 1.00 \\
\rowcolor{rapbg} \textbf{RAP (ours)} & \snd{1.147} & \bst{0.344} & \bst{1.616} & \bst{0.41} \\
\multicolumn{5}{@{}l}{\textit{SCAND, 20 official queries}} \\
1 round (default)~\cite{bar2025nwm} & \bst{1.307} & \snd{0.342} & \snd{2.022} & 1.00 \\
\rowcolor{rapbg} \textbf{RAP (ours)} & \snd{1.309} & \bst{0.338} & \bst{2.013} & \bst{0.51} \\
\bottomrule
\end{tabular}
\end{table}

\noindent\textbf{Controlled comparison on RECON.}
Table~\ref{tab:nwm_recon} compares the planners on the same NWM weights.
The 100 queries are the official RECON evaluation list of the NWM repository (36 recording sessions), planned with the released XL checkpoint, the sd-vae-ft-ema encoder, and LPIPS (AlexNet) scoring; default planning uses 120 candidates, 5 elites, 3 rollouts per candidate, and 250 denoising steps for one round, and RAP uses the rule above.
Per query, RAP's plan is identical to the default-budget plan on 60 queries, lower in ATE on 21, and higher on 19.
RAP keeps the error of the same planner at its default budget, 1.147 against 1.156 ATE, at 0.41 of the passes.
MPPI is a different sampler at the default passes and reads 1.123 ATE; on the 199 queries of new sessions, RAP's stop inside MPPI sampling stays within 0.01 ATE of MPPI, 1.188 against 1.179, at 0.41 of the passes (Table~\ref{tab:nwm200}).

\noindent\textbf{New recording sessions.}
The 200 queries come from the first block of 50 new-session queries and 150 further sessions unused before, one query per session, first round only; 199 of the 200 have a result.
RAP reads 1.238 ATE units (0.25\,m mean steps) against default's 1.233 on the 199 queries at 0.41 of the default budget's denoising passes, within the 0.05 ATE non-inferiority bound, and RAP's stop inside MPPI sampling is non-inferior to MPPI and lower than the default budget (1.188 against 1.233 on the 199, at 0.41 of the passes).
Table~\ref{tab:nwm200} gives every row.
The mean difference of $+0.0043$ ATE units is 0.35\% of the default budget's ATE.

\begin{table}[tp]
\centering
\caption{\textbf{NWM on new recording sessions: RAP stays within 0.005 ATE units of the default budget at 0.41 of the passes.} Mean ATE (mean-step units of 0.25\,m) over the 199 queries, one per session; passes: denoising evaluations relative to the default budget.}
\label{tab:nwm200}
\scriptsize
\setlength{\tabcolsep}{4pt}
\begin{tabular}{@{}lrr@{}}
\toprule
Row & Passes & ATE, 199 \\
\midrule
Default, one round & 1.00 & 1.233 \\
RAP & 0.41 & 1.238 \\
MPPI sampling & 1.00 & 1.179 \\
RAP's stop inside MPPI sampling & 0.41 & 1.188 \\
\bottomrule
\end{tabular}
\end{table}

\noindent\textbf{SCAND.}
On the 20 official SCAND queries, with the same released NWM weights and the estimate set on RECON, RAP reaches ATE 1.309 at 0.51 of the forward passes, against 1.307 for the default planner (Table~\ref{tab:scand}).

\begin{table}[tp]
\centering
\caption{\textbf{NWM on SCAND.} The same released NWM weights as on RECON and the estimate set on RECON; ATE in the mean-step-length unit of SCAND (0.38\,m), lower is better; passes: world-model rollouts relative to the default one-round planner.}
\label{tab:scand}
\scriptsize
\setlength{\tabcolsep}{4pt}
\begin{tabular}{@{}lrr@{}}
\toprule
Row (20 official SCAND queries) & Passes & ATE \\
\midrule
Default, one round & 1.00 & 1.307 \\
RAP & 0.51 & 1.309 \\
\bottomrule
\end{tabular}
\end{table}

\section{Reproducibility}
\label{supp:repro}

\noindent\textbf{Release.}
Code, configurations, start lists, and per-episode logs will be released.
All thresholds and constants were set on development data (the 430 development starts per task, the Meta-World development episodes, and the injected-error conditions of main Sec.~\ref{sec:law_evidence}) before the test starts were read; the short search was first set to five rounds on Cube and then to eight rounds chosen without any Cube result (Sec.~\ref{supp:rap}).
The transferred resolution ratio of each encoder family is fitted on the per-round records of the settings of the other families; the source settings are listed in the released configuration.

\noindent\textbf{Compute.}
Runs use B200 and RTX PRO 6000 GPUs.
Forward passes are counted per decision as candidates times rounds (9{,}000 at the default budget of the 30-round settings) or, for NWM, world-model rollouts per query (360 at the default budget), and do not depend on the accelerator; wall-clock ratios come from runs interleaved on the same card (Sec.~\ref{supp:closedloop}).
Within one GPU model, NWM runs are bit-reproducible across jobs and nodes, and every run records its GPU model.

\noindent\textbf{Data and licenses.}
All datasets and model weights are the public releases of their authors and are used under their licenses; RECON and SCAND are the public navigation recordings that NWM uses.

\noindent\textbf{Starts.}
The LeWM runs of the main table use 450 new starts per task, disjoint from the 430 development starts per task.
The Meta-World test episodes (200 per task) share no episode with the development episodes from which RAP takes its first 20 plans.
Confidence intervals reported in this supplement resample starts, settings, or whole recording sessions with 2{,}000 to 20{,}000 draws.

\clearpage

\end{document}